\documentclass[lettersize,journal]{IEEEtran}
\usepackage{amsmath,amsfonts}
\usepackage{algorithm}
\usepackage{algpseudocode}
\usepackage{array}
\usepackage[caption=false,font=normalsize,labelfont=sf,textfont=sf]{subfig} 
\usepackage{textcomp} 
\usepackage{stfloats}
\usepackage{url}
\usepackage{verbatim}
\usepackage{graphicx}
\usepackage{cite}
\usepackage{color,xcolor}
\usepackage{booktabs}       
\usepackage{hyperref}
\usepackage{multirow}
\usepackage{graphicx}
\usepackage{balance}   
\usepackage{flushend}
\usepackage{amssymb}   %
\usepackage{stfloats}
\usepackage{diagbox}
\usepackage{amsthm}
\renewcommand{\IEEEQED}{\IEEEQEDopen}
    
\usepackage{soul}
\usepackage{xcolor}

\usepackage{booktabs}
\usepackage{colortbl}

\begin{document}
\bstctlcite{IEEEtranBSTcontrol}

\title{PUFO: Proximal Utility-Guided Flow Optimization\\for High-Speed Visual Interception}
\author{{Zhongkai Chen, Xiaojia Xiang, Jiali Liu, Chao Yan, Han Zhou, Jie Jiang}%
\thanks{This work was supported in part by the National Natural Science Foundation of China under Grant 62403240, Grant 62533012, and Grant T2521006; in part by the Natural Science Foundation of Jiangsu Province under Grant BK20241396. \textit{(Corresponding author: Han Zhou; Chao Yan.)}}
\thanks{Zhongkai Chen, Xiaojia Xiang, Jiali Liu and Han Zhou are with College of Intelligence Science and Technology,
National University of Defense Technology, Changsha 410073, Hunan,
China (e-mail: \href{mailto:chenzhongkai@nudt.edu.cn}{chenzhongkai@nudt.edu.cn}, \href{mailto:xiangxiaojia@nudt.edu.cn}{xiangxiaojia@nudt.edu.cn}, \href{mailto:liujiali_ljl@nudt.edu.cn}{liujiali\_ljl@nudt.edu.cn} and \href{mailto:zhouhan@nudt.edu.cn}{zhouhan@nudt.edu.cn}).}%
\thanks{Chao Yan is with College of Automation Engineering, Nanjing University of Aeronautics and Astronautics, Nanjing 211106, Jiangsu, China (e-mail: \href{mailto:yanchao@nuaa.edu.cn}{yanchao@nuaa.edu.cn}).}%
\thanks{Jie Jiang is with China Academy of Launch Vehicle Technology, Beijing 100076, China (e-mail: \href{mailto:clanbo@sina.com}{clanbo@sina.com}).}%
\thanks{Project materials and supplementary information are available at: \href{https://kxzxs.github.io/PUFO-WEB/}{https://kxzxs.github.io/PUFO-WEB/}}%
\thanks{This work has been submitted to the IEEE for
    possible publication. Copyright may be transferred
    without notice, after which this version may no longer
    be accessible.}%
}

\markboth{}%
{Shell \MakeLowercase{\textit{et al.}}: A Sample Article Using IEEEtran.cls for IEEE Journals}

\maketitle
\makeatletter
\def\th@newremark{\th@remark\thm@headfont{\bfseries}}
\newcommand*{\revise}[1]{{\textcolor{blue}{#1}}}
\theoremstyle{newremark}
\newtheorem{remark}{Remark}
\newtheorem{proposition}{Proposition}

\begin{abstract}
Autonomous high-speed interception with aerial robots is
vital for security-critical applications. However, achieving
fast and reliable interception with onboard monocular
vision remains challenging, as it requires coordinating
perception and high-speed control under partial
observability and target uncertainty.
In this article, we propose Proximal Utility-Guided Flow
Optimization (PUFO), a flow-based online reinforcement learning
framework for high-speed visual interception. PUFO models the action distribution using a conditional
continuous normalizing flow that transforms Gaussian noise
into actions conditioned on onboard observations, and updates
the policy through a velocity-field proximal surrogate. To further shape the flow
policy toward desirable behavior, we introduce a utility-guided
matching mechanism to prioritize actions sampled from a reference
policy using a utility critic and a behavioral proximity penalty.
This mechanism guides policy improvement during training
without adding deployment overhead. Extensive
simulations demonstrate that PUFO outperforms state-of-the-art
baselines in interception success, efficiency, and
generalization under both in-distribution and
out-of-distribution target motions. Outdoor flight experiments
further validate zero-shot deployment on a physical quadrotor
against moving ground and aerial targets, including interception
of a cruising aerial target at $17.63\,\mathrm{m/s}$.
\end{abstract}


\section{INTRODUCTION}

Over the past decade, autonomous aerial robots have
found widespread applications in both civilian and
military domains, owing to characteristics such as
three-dimensional mobility and deployment flexibility~\cite{xiao2025vision,zhang2025falcon}.
Advances in aerial autonomy have further enabled agile
flight across a range of time-critical tasks, as
demonstrated in drone racing~\cite{hanover2024survey},
autonomous navigation~\cite{penicka2022learning},
and aerobatic control~\cite{han2025reactive}.
Driven by growing security needs, autonomous interception
using aerial robots has attracted increasing research
interest~\cite{yang2025highspeed,liu2026planar}.

Monocular vision offers a lightweight sensing
solution for high-speed interception without external
target localization, making it well suited to aerial
platforms with limited payload capacity~\cite{zhang2026oracle}.
However, monocular images provide partial
information about target motion, complicating interception
when the target maneuvers unpredictably.
With a camera rigidly mounted on the vehicle,
aggressive maneuvers alter the viewing direction,
making rapid closing difficult to reconcile with
continuous target visibility.
Achieving fast and reliable interception under these
perception and control constraints remains an open challenge.

\begin{figure}[!t]
\centering
\includegraphics[width=\linewidth]{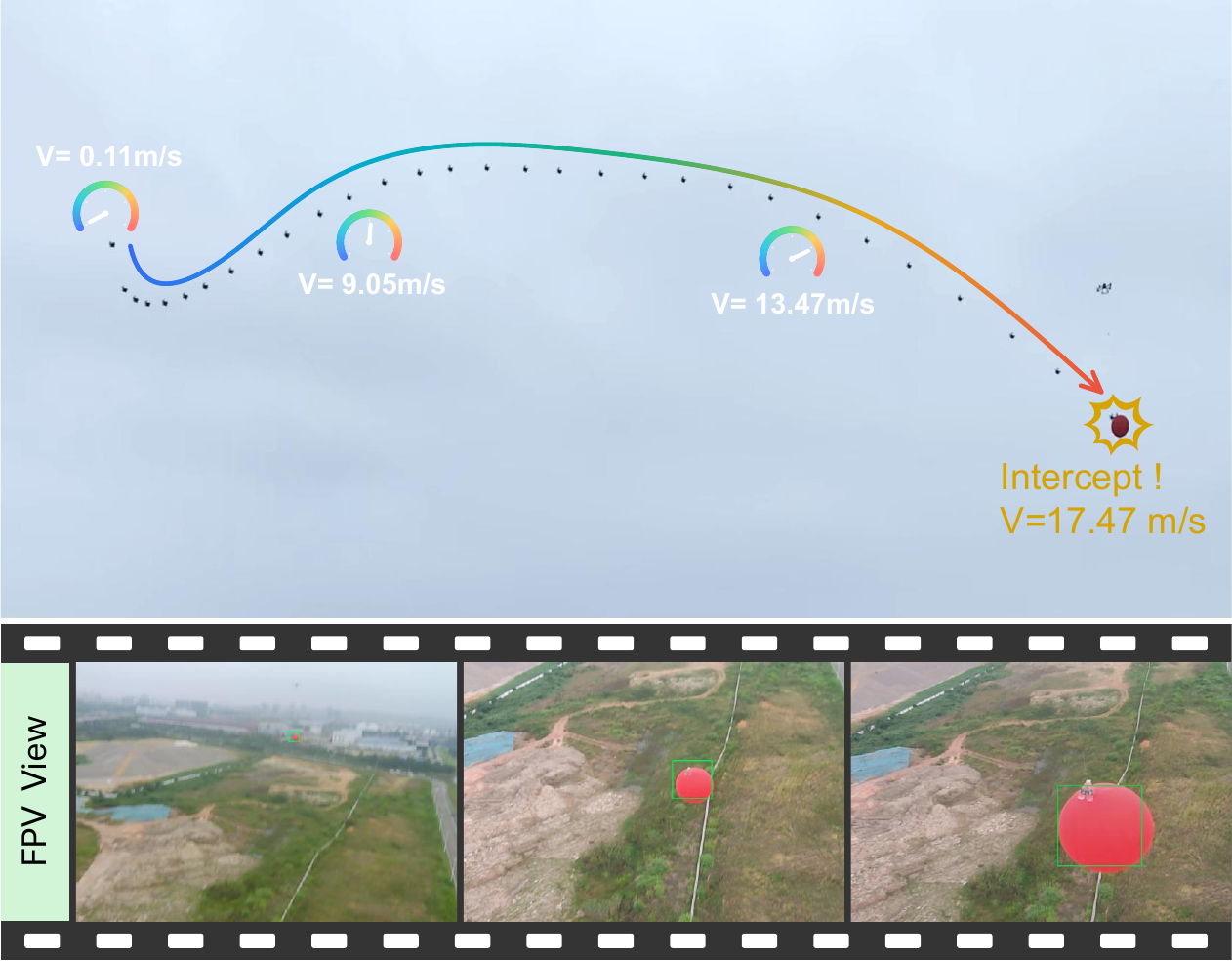}
\caption{Outdoor visual interception experiments with zero-shot deployment
of PUFO. The quadrotor autonomously
intercepts an aerial target at $17.47\,\mathrm{m/s}$.
The upper panel shows the interception trajectory with speed
annotations, while the lower panels show onboard camera views.}
\label{fig:s2r_transfer}
\end{figure}

Existing work on visual interception has explored
location estimation-based
methods~\cite{vrba2019onboard,vrba2022autonomous,tao2022optimal,li2023bearingonly}
and image-based visual servoing
(IBVS)~\cite{yang2020autonomous,yang2025highspeed,yan2025precise}.
The former reconstructs the target state from visual measurements before
guidance synthesis, whereas the latter generates control commands by
regulating image-plane errors.
However, both approaches prescribe the interception strategy through
hand-crafted intermediate representations and feedback laws, leaving
system-level behavior to emerge indirectly from interactions among multiple
designed components. Coordinating coupled objectives through such a structure
leads to increasingly complex and task-specific control design as engagement
conditions vary.

Online reinforcement learning (RL) avoids such hand-crafted
decompositions and directly optimizes closed-loop behavior from
cumulative interaction outcomes~\cite{kaufmann2023champion}.
By jointly balancing multiple objectives, RL has demonstrated
strong performance in complex robotic
control~\cite{radosavovic2024realworld,haarnoja2024learning}.
Recent studies have explored RL for autonomous
interception~\cite{ren2025maneuvering,giral2026intercepting,anoruo2026learning}.
However, these efforts remain confined to simulation and rely on
idealized target observations without accounting for onboard
visual constraints or physical deployment.
Moreover, online continuous-control RL commonly parameterizes
policies as unimodal Gaussian action
distributions~\cite{yin2025taco}, limiting their ability to
represent multiple action modes.

In recent years, generative policies have been increasingly adopted for robot
policy learning.
By modeling non-Gaussian and multimodal action
distributions~\cite{chi2025diffusionpolicy,pmlr-v270-chisari25a,zhang2025flowpolicy},
these policies provide a more expressive policy representation, with action
samples generated through iterative denoising or flow
integration~\cite{NEURIPS2020_4c5bcfec,lipman2023flow}.
Unlike Gaussian policies with closed-form action densities, generative policies
require likelihood evaluation over the iterative generation process,
complicating their direct integration into standard on-policy
optimization~\cite{xu2025diffusion,choi2026review}.
Existing methods address this difficulty by either recovering tractable
likelihoods or replacing exact likelihood ratios with proxy
objectives~\cite{ren2024dppo,ding2025genpo,yi2026flow}.
However, these approaches focus primarily on enabling optimization within
established learning frameworks, leaving the expressive power of generative
policies as a passive representational property rather than an active mechanism
for policy improvement.

In this work, we propose Proximal Utility-Guided Flow
Optimization (PUFO), a flow-based online RL framework for
high-speed visual interception. PUFO adopts a flow-based policy
representation parameterized by a conditional continuous
normalizing flow (CNF) that transforms Gaussian noise into
actions conditioned on onboard observations. To turn the
expressive capacity of this policy into an active mechanism for
policy improvement, we introduce utility-guided matching.
Actions sampled from a reference policy are evaluated by an
action-conditioned utility critic with a behavioral proximity
penalty, and prioritized by their regularized utility to
construct matching targets. During training, this utility-guided
matching objective is jointly optimized with a velocity-field
proximal surrogate using rollout trajectories, while incurring
no additional evaluation or selection overhead at deployment.
Extensive simulations demonstrate improved interception
performance over state-of-the-art baselines. Incorporating
system identification, asynchronous perception modeling, and
domain randomization during training further enables zero-shot
outdoor deployment on a physical quadrotor
(see Fig.~\ref{fig:s2r_transfer}) against both ground
and aerial targets, achieving interception of a cruising aerial
target at $17.63\,\mathrm{m/s}$.

To the best of our knowledge, this is the first flow-based online
RL framework for high-speed visual interception.
The main contributions of this work are summarized as follows:
\begin{enumerate}
\item We propose PUFO, a flow-based online RL framework for
high-speed visual interception. By combining a conditional CNF
policy with a velocity-field proximal surrogate, PUFO captures
multimodal maneuver distributions and directly learns agile
closed-loop interception policies from onboard observations.

\item We develop a utility-guided matching mechanism that turns
the expressiveness of the flow policy into an active
policy-improvement signal. Using an action-conditioned utility
critic and a behavioral proximity penalty over actions sampled
from a reference policy, it constructs regularized
utility-weighted matching targets that improve interception
efficiency and generalization.

\item We validate PUFO through comprehensive simulation
evaluations and outdoor flight experiments. The results
demonstrate that PUFO outperforms state-of-the-art baselines
in interception performance and generalization, and achieves
reliable zero-shot deployment on a physical quadrotor.
\end{enumerate}

The remainder of this paper is organized as follows. Section~\ref{sec:related_work}
reviews related work. Section~\ref{sec:system_model} introduces the system
model. Section~\ref{sec:methodology} presents PUFO.
Section~\ref{sec:experiments} reports simulation results, and
Section~\ref{sec:outdoor_experiments} details outdoor flight experiments.
Finally, Section~\ref{sec:conclusions} concludes this work.

\section{RELATED WORK} 
\label{sec:related_work}

In this section, we review related work across three areas:
autonomous target interception, RL for agile flight, and
generative policies in RL.

\subsection{Autonomous Target Interception}

Location estimation-based methods reconstruct the target state
from visual measurements before generating interception commands.
Representative systems combine visual detection, stereo sensing,
and marker-less localization to recover the relative target
state~\cite{vrba2019onboard,vrba2022autonomous}. Subsequent work
incorporates multi-rate filtering and terminal-velocity guidance,
using estimated target velocity and acceleration to reduce the
maneuvering demand on the interceptor~\cite{tao2022optimal}.
For bearing-only sensing, observability-aware guidance improves
target-motion estimation through helical
excitation~\cite{li2023bearingonly}, while cooperative
spatial--temporal triangulation uses multiple bearing observers
to recover target motion~\cite{zheng2025spatial}. The performance
of these methods depends on the accuracy, latency, and observability
of the reconstructed target state.

IBVS methods instead close the
control loop directly on visual errors. Early monocular systems
demonstrated that image features can be mapped to thrust and
angular-rate commands for autonomous
interception~\cite{yang2020autonomous}. Subsequent developments
incorporate quadrotor dynamics, image-plane geometry, delay
compensation, and field-of-view (FOV) constraints into the control
design~\cite{wang2023imagebased,yang2025highspeed,yan2025precise}.
Other studies extend the sensing and maneuvering capabilities
through camera-network visual servoing and line-of-sight-constrained
guidance~\cite{wang2025camera,yang2025losinterceptability,liu2026planar}.
Despite these advances, interception behavior remains governed
by predefined visual errors and feedback laws.

RL-based methods have also been investigated to learn
interception policies directly from interaction. Recent works
apply recurrent RL to compensate guidance laws using
line-of-sight rate measurements~\cite{ren2025maneuvering},
train model-based and model-free agents against maneuvering
targets~\cite{giral2026intercepting}, and optimize agile
interception via analytical policy
gradients~\cite{anoruo2026learning}. Nevertheless, these studies
are validated only in simulation and omit onboard sensing,
limiting their sim-to-real (S2R) transfer.

In contrast, our approach learns a vision-based interception
policy via RL directly from onboard monocular observations and
proprioceptive measurements, explicitly addressing visual
constraints for zero-shot deployment rather than relying on
fixed feedback laws or idealized target states.

\subsection{Reinforcement Learning for Agile Flight} 

RL has been increasingly used for agile quadrotor flight,
where the learned controllers map onboard observations directly to high-frequency
control commands. In cluttered flight, early studies train RL policies
for fast obstacle avoidance under disturbances and partial observability~\cite{penicka2022learning,kulkarni2024reinforcement}.
Subsequent work then extends this setting to perception-aware and speed-adaptive
flight in clutter~\cite{song2023learning,zhao2024learning,yu2025mavrl}, and to
safe flight among moving obstacles~\cite{xu2025navrl}.
RL has also been applied to drone racing and aerobatic control, which require
control decisions near the physical limits of the
vehicle~\cite{kaufmann2023champion,geles2024demonstrating,yin2025taco,han2025reactive}.
These studies show that RL can capture agile flight behaviors beyond fixed tracking or guidance laws.

Despite this progress, high-speed visual interception imposes
different requirements from these agile-flight tasks. Navigation
and obstacle avoidance emphasize collision-free progress, drone
racing requires traversal through prescribed gates, and aerobatic
control focuses on executing specified maneuvers. Visual interception
requires the quadrotor to close on a moving target while maintaining
visual contact and accommodating changes in target motion.
Our work extends flow-based RL to this setting,
learning an interception policy that jointly considers interception
efficiency, target visibility, and maneuver feasibility.

\subsection{Generative Policies in Reinforcement Learning} 

Diffusion and flow matching models have been adopted as policy
representations for robot learning. Diffusion policies generate
actions through iterative denoising~\cite{chi2025diffusionpolicy},
while flow-based policies transform source noise into actions
through learned continuous dynamics~\cite{lipman2023flow,liu2023flow}.
Recent studies extend these representations to RL,
enabling policy optimization through
interaction~\cite{wang2024diffusion,yi2026flow}.

A central challenge is incorporating the iterative action-generation
process into policy optimization. Existing methods address this
challenge through different formulations. Some recover tractable
likelihoods by reformulating the generative process into Gaussian
transition steps or constructing invertible diffusion
mappings~\cite{ren2024dppo,ding2025genpo}. Others optimize diffusion
policies through actor--critic objectives without explicitly
computing proximal likelihood ratios~\cite{wang2024diffusion}.
For flow policies, flow-based methods construct surrogate
objectives from conditional flow-matching loss
differences~\cite{mcallister2025flow,yi2026flow}.

Our work adopts a proximal surrogate based on velocity-field
discrepancy for flow-policy updates~\cite{yang2026policyflow}.
To further exploit the representational capacity of the flow policy,
we introduce a utility-guided matching objective
that shapes policy learning through guidance weights over sampled
actions based on estimated utility and behavioral proximity.

\section{System Model and Problem Formulation}
\label{sec:system_model}
\label{sec:visual_interception_simulator}

In this section, we present the quadrotor dynamics and
visual measurement model, followed by the problem formulation
for learning a high-speed visual interception policy.

\subsection{Quadrotor Dynamics}

The quadrotor is modeled as a six-degree-of-freedom rigid body
with aerodynamic drag and first-order motor dynamics.
The coupled translational, rotational, and rotor-thrust
dynamics are expressed as~\cite{kaufmann2023champion,chen2025matters}
\begin{equation}
\dot{\mathbf{x}}
=
\begin{bmatrix}
\dot{\mathbf{p}}^{W}\\
\dot{\mathbf{q}}\\
\dot{\mathbf{v}}^{W}\\
\dot{\boldsymbol{\omega}}^{B}\\
\dot{\mathbf{f}}
\end{bmatrix}
=
\begin{bmatrix}
\mathbf{v}^{W}\\
\frac{1}{2}\mathbf{q}\otimes[\boldsymbol{\omega}^{B},0]^{\top}\\
\mathcal{Q}_{\mathbf{q}}(\mathbf{e}_3)T/m
+\mathbf{g}^{W}
+\mathcal{Q}_{\mathbf{q}}(\mathbf{D}_{a}^{B})/m\\
\mathbf{J}^{-1}
\left(
\mathbf{M}
-\boldsymbol{\omega}^{B}\times\mathbf{J}\boldsymbol{\omega}^{B}
-\mathbf{D}_{r}\boldsymbol{\omega}^{B}
\right)\\
(\mathbf{f}_{\mathrm{cmd}}-\mathbf{f})/\tau_{m}
\end{bmatrix},
\label{eq:quad_full_dynamics}
\end{equation}
where $\mathbf{p}^{W}$ and $\mathbf{v}^{W}$ denote the
world-frame position and velocity, $\mathbf{q}$ is the
attitude quaternion, and $\boldsymbol{\omega}^{B}$ is the
body-frame angular velocity. The total thrust and torque
are denoted by $T$ and $\mathbf{M}$, respectively, and
$\mathbf{f}=[f_1,f_2,f_3,f_4]^{\top}$ is the rotor-thrust
state. The operator $\mathcal{Q}_{\mathbf{q}}(\cdot)$ rotates
a body-frame vector to the world frame using $\mathbf{q}$,
and $\otimes$ denotes quaternion multiplication.
The vector $\mathbf{e}_3=[0,0,1]^{\top}$ specifies the
body-frame thrust axis, and
$\mathbf{g}^{W}=[0,0,-g]^{\top}$ is the gravity vector,
where $g$ denotes the gravitational acceleration.
The parameters $m$, $\mathbf{J}$, $\mathbf{D}_{r}$,
and $\tau_m$ denote the mass, inertia matrix, rotational
damping matrix, and motor time constant, respectively.

The aerodynamic drag is modeled using linear and quadratic
terms in the body-frame relative air velocity~\cite{wu2026precise}:
\begin{equation}
\begin{aligned}
\mathbf{D}_{a}^{B}
&=
-
\left(
\mathbf{D}_{\ell}\odot\mathbf{v}_{a}^{B}
+\mathbf{D}_{q}\odot\mathbf{v}_{a}^{B}\odot|\mathbf{v}_{a}^{B}|
\right),\\
\mathbf{v}_{a}^{B}
&=
\mathcal{Q}_{\mathbf{q}}^{-1}
\left(
\mathbf{v}^{W}
-\mathbf{v}_{\mathrm{wind}}^{W}
\right),
\end{aligned}
\label{eq:aerodynamic_drag}
\end{equation}
where $\mathbf{v}_{\mathrm{wind}}^{W}$ is the world-frame
wind velocity, $\mathbf{D}_{\ell}$ and $\mathbf{D}_{q}$
are the linear and quadratic drag coefficient vectors,
and $\odot$ denotes element-wise multiplication.

The quadrotor receives a desired normalized collective thrust
command $u_T$ and a body-rate vector
$\boldsymbol{\omega}_{\mathrm{cmd}}^{B}$, with $u_T$ mapped
to the commanded collective thrust as
\begin{equation}
T_{\mathrm{cmd}}
=
s_T(k_2u_T^2+k_1u_T)+b_T,
\label{eq:thrust_mapping}
\end{equation}
where $k_1$, $k_2$, $s_T$, and $b_T$ are thrust-map
coefficients. A PID rate controller tracks the desired
body rates and generates the torque command
$\mathbf{M}_{\mathrm{cmd}}$. The commanded collective
thrust and torque are allocated to the four rotors as
\begin{equation}
\mathbf{f}_{\mathrm{cmd}}
=
\mathbf{A}^{-1}
\begin{bmatrix}
T_{\mathrm{cmd}}\\
\mathbf{M}_{\mathrm{cmd}}
\end{bmatrix},
\end{equation}
with the allocation matrix
\begin{equation}
\mathbf{A} =
\begin{bmatrix}
1 & 1 & 1 & 1\\
d & -d & -d & d\\
-d & d & -d & d\\
c_{\tau} & c_{\tau} & -c_{\tau} & -c_{\tau}
\end{bmatrix},
\quad
d=\frac{l}{\sqrt{2}},
\end{equation}
where $l$ is the arm length and $c_{\tau}$ is the torque coefficient.

The rotor-thrust state $\mathbf{f}$ evolves according to
the motor dynamics in \eqref{eq:quad_full_dynamics}
and determines the realized thrust and torque:
\begin{equation}
\begin{bmatrix}
T\\
\mathbf{M}
\end{bmatrix}
=
\mathbf{A}\mathbf{f}.
\end{equation}

\subsection{Visual Measurement Model}

The visual measurement model describes the image-plane
measurements available to the interceptor through calibrated
geometric projection using a pinhole camera model.
The target is represented by a geometric envelope whose
projection is determined by the camera intrinsics and
extrinsics. For the $k$th captured frame, the nominal
measurement is defined as
\begin{equation}
\begin{aligned}
\mathbf{c}_{k}^{\mathrm{geo}}
&=
[u_{k}^{\mathrm{geo}},v_{k}^{\mathrm{geo}}]^{\top},\\
\mathbf{b}_{k}^{\mathrm{geo}}
&=
[w_{k}^{\mathrm{geo}},h_{k}^{\mathrm{geo}}]^{\top},\\
m_{k}^{\mathrm{geo}}
&\in
\{0,1\},
\end{aligned}
\label{eq:geometric_detection}
\end{equation}
where $\mathbf{c}_{k}^{\mathrm{geo}}$ and
$\mathbf{b}_{k}^{\mathrm{geo}}$ denote the projected target
center and bounding-box size, respectively.
The geometric visibility $m_{k}^{\mathrm{geo}}$ indicates
whether the projected target lies within the FOV.

Detection uncertainty is represented by perturbations
to the nominal target center and bounding-box size:
\begin{equation}
\begin{aligned}
\mathbf{c}_{k}^{\mathrm{det}}
&=
\mathbf{c}_{k}^{\mathrm{geo}}
+
\boldsymbol{\zeta}_{c,k},\\
\mathbf{b}_{k}^{\mathrm{det}}
&=
\mathbf{b}_{k}^{\mathrm{geo}}
\odot
\exp\left(\boldsymbol{\zeta}_{b,k}\right),
\end{aligned}
\label{eq:detection_perturbation}
\end{equation}
where $\boldsymbol{\zeta}_{c,k}$ and
$\boldsymbol{\zeta}_{b,k}$ represent temporally correlated
errors in target localization and bounding-box scale,
respectively. Intermittent perception failures are modeled
as missed and spurious detections. A missed detection
invalidates the measurement despite geometric visibility,
whereas a spurious detection replaces the target measurement
with a spatially inconsistent bounding box.

Visual measurements are acquired asynchronously with respect
to the control steps and become available after a detection
latency:
\begin{equation}
t_{k}^{\mathrm{avail}}
=
t_{k}^{\mathrm{cap}}
+
\delta_{k}^{\mathrm{det}},
\label{eq:detection_latency}
\end{equation}
where $t_{k}^{\mathrm{cap}}$ and $t_{k}^{\mathrm{avail}}$
denote the capture and availability times, respectively,
and $\delta_{k}^{\mathrm{det}}$ is the detection latency.

\subsection{POMDP Formulation}
\label{sec:pomdp_formulation}
\label{sec:observation_reward_design}

The interceptor relies solely on onboard measurements,
without access to the ground-truth target position.
Visual feedback from the onboard monocular camera is limited
by the camera FOV and detection latency.
Under this sensing configuration, we model high-speed visual
interception as a partially observable Markov decision
process (POMDP), represented by
$(\mathcal{S},\mathcal{A},\mathcal{P},\mathcal{R},
\mathcal{O},\mathcal{Z},\gamma)$, where $\mathcal{S}$,
$\mathcal{A}$, and $\mathcal{O}$ denote the state, action,
and observation spaces, respectively. The transition model
$\mathcal{P}$ governs the system dynamics, $\mathcal{Z}$
maps the underlying state to available observations,
$\mathcal{R}$ defines the reward, and $\gamma\in(0,1)$
is the discount factor. At step $t$, the policy selects
an action $\mathbf{u}_t\sim\pi_{\theta}(\cdot\mid\mathbf{o}_t)$
from the onboard observation $\mathbf{o}_t$. The system
transitions to $\mathbf{s}_{t+1}$ according to
$\mathcal{P}(\mathbf{s}_{t+1}\mid\mathbf{s}_t,\mathbf{u}_t)$
and provides a reward $R_t$. The policy is optimized
to maximize the expected discounted return
$J(\theta)=\mathbb{E}_{\pi_{\theta}}[\sum_{t=0}^{\mathcal{T}-1}\gamma^t R_t]$,
where $\mathcal{T}$ denotes the episode length.

\subsubsection{Observation Space}
\begin{figure}[!t]
\centering
\includegraphics[width=0.95\linewidth]{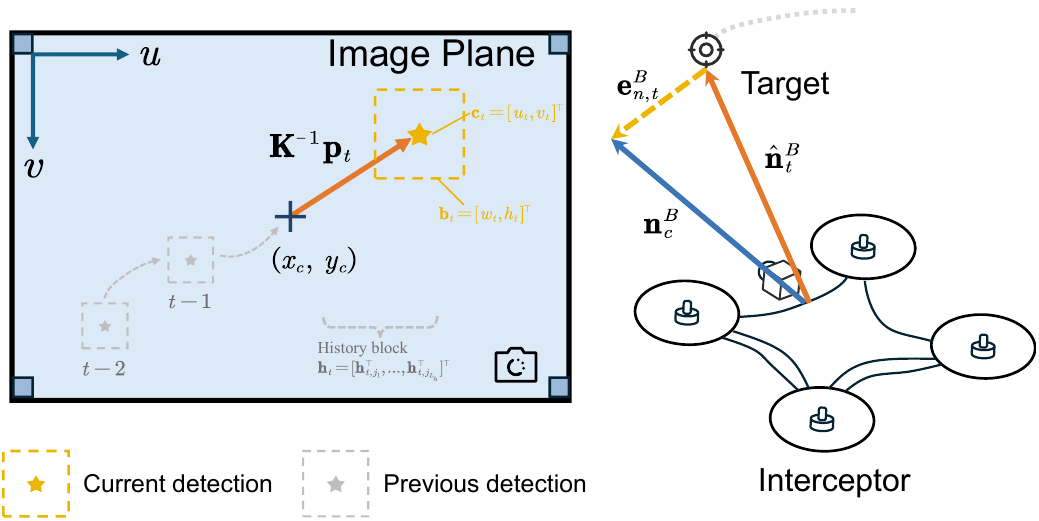}
\caption{Image-plane detection and line-of-sight (LOS) geometry used in the visual observation. Current and previous detections provide the image-plane cues and temporal history, while the target bearing and camera optical axis define the body-frame LOS alignment error used by the policy.}
\label{fig:los_geometry}
\end{figure}

The policy observation $\mathbf{o}_t$ consists of a
proprioceptive component $\mathbf{o}_t^{\mathrm{prop}}$
and a visual component $\mathbf{o}_t^{\mathrm{vis}}$.
The proprioceptive component is defined as
\begin{equation}
\mathbf{o}_{t}^{\mathrm{prop}}
=
[
(\mathbf{z}_{t}^{B})^{\top},
(\mathbf{v}_{t}^{B})^{\top},
(\boldsymbol{\omega}_{t}^{B})^{\top},
\mathbf{u}_{t-1}^{\top}
]^{\top},
\end{equation}
where $\mathbf{z}_{t}^{B}=\mathcal{Q}_{\mathbf{q}_t}^{-1}([0,0,1]^{\top})$ denotes the world-up direction in the body frame, and $\mathbf{u}_{t-1}$ is the previous action. The visual component maps the target detections $(\mathbf{c}_{t},\mathbf{b}_{t},m_t)$ to geometric observations:
\begin{equation}
\mathbf{o}_{t}^{\mathrm{vis}}
=
[
(\mathbf{e}_{n,t}^{B})^{\top},
{\mathbf{b}}_{t}^{\top},
m_t,
\mathbf{h}_{t}^{\top}
]^{\top},
\end{equation}
where ${\mathbf{b}}_{t}=\overline{\mathbf{b}}_{t}^{\alpha_b}$ with $0<\alpha_b<1$ rescales the normalized bounding-box size to emphasize distance cues. The term $\mathbf{e}_{n,t}^{B}$ denotes the line-of-sight (LOS)
error vector in the body frame~\cite{yang2025highspeed}. It is defined as the
difference between the target bearing corresponding to the detected image
center and the camera optical axis
$\mathbf{n}_{c}^{B}=[1,0,0]^{\top}$, as illustrated in
Fig.~\ref{fig:los_geometry}. Unlike raw image-plane
errors, the LOS error incorporates the camera intrinsic matrix
$\mathbf{K}$ and the camera-to-body calibration quaternion
$\mathbf{q}_{BC}$:

\begin{equation}
\mathbf{e}_{n,t}^{B}
=
\hat{\mathbf{n}}_{t}^{B}
-
\mathbf{n}_{c}^{B},
\label{eq:los_error}
\end{equation}

\begin{equation}
\hat{\mathbf{n}}_{t}^{B}
=
\frac{
\mathcal{Q}_{\mathbf{q}_{BC}}
\left(
\mathbf{K}^{-1}\mathbf{p}_{t}
\right)
}{
\left\|
\mathcal{Q}_{\mathbf{q}_{BC}}
\left(
\mathbf{K}^{-1}\mathbf{p}_{t}
\right)
\right\|_2
},
\label{eq:target_bearing}
\end{equation}
where $\mathbf{p}_{t}=[u_t,v_t,1]^{\top}$ is the homogeneous pixel
coordinate of the detected image center, and
$\mathcal{Q}_{\mathbf q_{BC}}(\cdot)$ denotes the vector rotation
from the camera frame to the body frame using quaternion
$\mathbf q_{BC}$.

To capture short-term visual changes, we further augment the visual
observation with history information:
\begin{equation}
\begin{aligned}
\mathbf{h}_{t}
&=
[
\mathbf{h}_{t,j_1}^{\top},
\ldots,
\mathbf{h}_{t,j_{L_h}}^{\top}
]^{\top},\\
\mathbf{h}_{t,j}
&=
[
\Delta\overline{\mathbf{c}}_{t,j}^{\top},
\Delta\overline{\mathbf{b}}_{t,j}^{\top},
m_{t-j},
m_t m_{t-j}
]^{\top},
\end{aligned}
\end{equation}
where $L_h$ denotes the number of history entries and
$\{j_\ell\}_{\ell=1}^{L_h}$ specifies the selected temporal lags.
$\Delta\overline{\mathbf{c}}_{t,j}
=
\overline{\mathbf{c}}_{t}
-
\overline{\mathbf{c}}_{t-j}$
and
$\Delta\overline{\mathbf{b}}_{t,j}
=
\overline{\mathbf{b}}_{t}
-
\overline{\mathbf{b}}_{t-j}$
represent temporal differences in the normalized target center and
bounding box size, respectively. The binary terms $m_{t-j}$ and $m_t m_{t-j}$ indicate the validity of
the historical detection and temporal differences,
respectively. 

\subsubsection{Action Space}
The policy outputs collective thrust and body rates (CTBR)
commands:
\begin{equation}
\mathbf{u}_t
=
\left[
u_{T,t},
(\boldsymbol{\omega}_{\mathrm{cmd},t}^{B})^{\top}
\right]^{\top},
\label{eq:ctbr_action}
\end{equation}
where $u_{T,t}$ is the normalized collective thrust command
and $\boldsymbol{\omega}_{\mathrm{cmd},t}^{B}
=[\omega_{\mathrm{cmd},t,x},
\omega_{\mathrm{cmd},t,y},
\omega_{\mathrm{cmd},t,z}]^{\top}$
specifies the commanded body angular velocities associated
with roll, pitch, and yaw, respectively.
The commands satisfy
\begin{equation}
\begin{aligned}
u_T^{\min}
&\leq u_{T,t}\leq u_T^{\max},\\
\omega_i^{\min}
&\leq \omega_{\mathrm{cmd},t,i}
\leq \omega_i^{\max},
\quad i\in\{x,y,z\},
\end{aligned}
\label{eq:action_bounds}
\end{equation}
where the superscripts $\min$ and $\max$ denote the lower
and upper command bounds, respectively.

\subsubsection{Reward Function}
The objective of high-speed visual interception is to strike the target as rapidly as possible. In our task setting, the interceptor is equipped with a rigidly mounted onboard camera with a finite FOV and operates without external target localization information. The target should therefore remain observable throughout the approach, since target loss in the image plane directly breaks the visual feedback loop required for interception. Excessively aggressive terminal maneuvers can also exceed the multicopter's dynamic limits, reducing terminal stability and interception accuracy~\cite{yan2025precise}. Accordingly, we define the overall reward as
\begin{equation}
\begin{aligned}
R_t
=&
R_{\mathrm{dist},t}
+
R_{\mathrm{vis},t}
+
R_{\mathrm{vel},t}
+
R_{\mathrm{reg},t}
+
R_{\mathrm{term},t}.
\end{aligned}
\label{eq:reward_total}
\end{equation}
The distance reward $R_{\mathrm{dist},t}$ combines immediate progress toward the target
with a penalty on the remaining separation:
\begin{equation}
\begin{aligned}
R_{\mathrm{dist},t}
&=
w_{\Delta d}\,\Delta d_t
-
w_d
\left(
1-\exp(-d_t)
\right),
\end{aligned}
\label{eq:reward_distance}
\end{equation}
where $d_t=\|\mathbf{p}_{T,t}^{W}-\mathbf{p}_{I,t}^{W}\|_2$ denotes the
Euclidean distance between the target and the interceptor in the world
frame, and $\Delta d_t=d_{t-1}-d_t$ denotes the closing progress toward
the target. Here, $w_{(\cdot)}$ denotes a scalar weighting coefficient for each reward term.

The visual reward $R_{\mathrm{vis},t}$ accounts for target visibility, LOS-alignment improvement,
and LOS alignment error:
\begin{equation}
\begin{aligned}
R_{\mathrm{vis},t}
=
w_m \left(2m_t-1\right)
+
w_{\Delta e}\,\Delta e_{n,t}
-
w_e e_{n,t},
\end{aligned}
\label{eq:reward_visual}
\end{equation}
where $e_{n,t}=\|\mathbf{e}_{n,t}^{B}\|_2$ is the LOS alignment error magnitude, with $\mathbf{e}_{n,t}^{B}$ defined in \eqref{eq:los_error}, and $\Delta e_{n,t}=e_{n,t-1}-e_{n,t}$ captures the improvement in LOS alignment.

The velocity reward $R_{\mathrm{vel},t}$ incentivizes high-speed approach flight toward the target:
\begin{equation}
\begin{aligned}
R_{\mathrm{vel},t}
&=
w_c v_{\mathrm{app},t}
-
w_l
\left\|
\mathbf{v}_{\mathrm{lat},t}^B
\right\|_2^2,
\end{aligned}
\label{eq:reward_velocity}
\end{equation}
where $v_{\mathrm{app},t}=(\mathbf{v}_t^B)^{\top}\hat{\mathbf{r}}_t^B$ is the approach speed projected along the body-frame target direction, with $\hat{\mathbf{r}}_t^B$ the unit vector pointing from the interceptor to the target, and $\mathbf{v}_{\mathrm{lat},t}^B = \mathbf{v}_t^B - v_{\mathrm{app},t}\hat{\mathbf{r}}_t^B$ represents the residual lateral component.

The regularization reward $R_{\mathrm{reg},t}$ encourages dynamic feasibility and smooth flight throughout the approach:
\begin{equation}
\begin{aligned}
R_{\mathrm{reg},t}
={}&
- w_{\mathrm{att}}
\left[
\frac{[|\Theta_{\phi,t}|-\Theta_{\phi,\mathrm{s}}]_+^2}
{(\Theta_{\phi,\mathrm{h}}-\Theta_{\phi,\mathrm{s}})^2}
+
\frac{[|\Theta_{\theta,t}|-\Theta_{\theta,\mathrm{s}}]_+^2}
{(\Theta_{\theta,\mathrm{h}}-\Theta_{\theta,\mathrm{s}})^2}
\right] \\
& - w_{\omega} \left\| \boldsymbol{\omega}_t^B \right\|- w_u \left\| \mathbf{u}_t-\mathbf{u}_{t-1} \right\|_2^2 ,
\end{aligned}
\label{eq:reward_reg}
\end{equation}
where $\Theta_{\phi,t}$ and $\Theta_{\theta,t}$ denote the roll and pitch angles,
$\Theta_{\phi,\mathrm{s}}$ and $\Theta_{\theta,\mathrm{s}}$ are the soft limits, and
$\Theta_{\phi,\mathrm{h}}$ and $\Theta_{\theta,\mathrm{h}}$ are the hard limits, beyond
which the episode is immediately terminated. The operator $[\cdot]_+$ is
defined as $\max(\cdot,0)$.

Finally, the terminal reward $R_{\mathrm{term},t}$ promotes terminal stability and dynamic
feasibility at interception:
\begin{equation}
\begin{aligned}
R_{\mathrm{term},t}
&=
s_t
\left[
w_s
+
w_h q_{\mathrm{acc},t}
+
w_a v_{\mathrm{app},t}
-
w_q
\left(
1-q_{\mathrm{safe},t}
\right)
\right],
\end{aligned}
\label{eq:reward_terminal}
\end{equation}
where $s_t=\mathbb{I}(d_t\le r_T)$ denotes the success indicator and
$r_T$ is the target size. The accuracy score
$q_{\mathrm{acc},t}=1-\operatorname{clip}(d_t/r_T,0,1)$ measures terminal
hit accuracy, while
$q_{\mathrm{safe},t}
=
\exp(-\beta_{\phi}|\Theta_{\phi,t}|
-\beta_{\omega}\|\boldsymbol{\omega}_t^B\|-\beta_u\|\mathbf{u}_t\|)$
penalizes aggressive terminal states.

\begin{figure*}[!t]
\centering
\IfFileExists{figs/method_overview.pdf}
{\includegraphics[width=\textwidth]{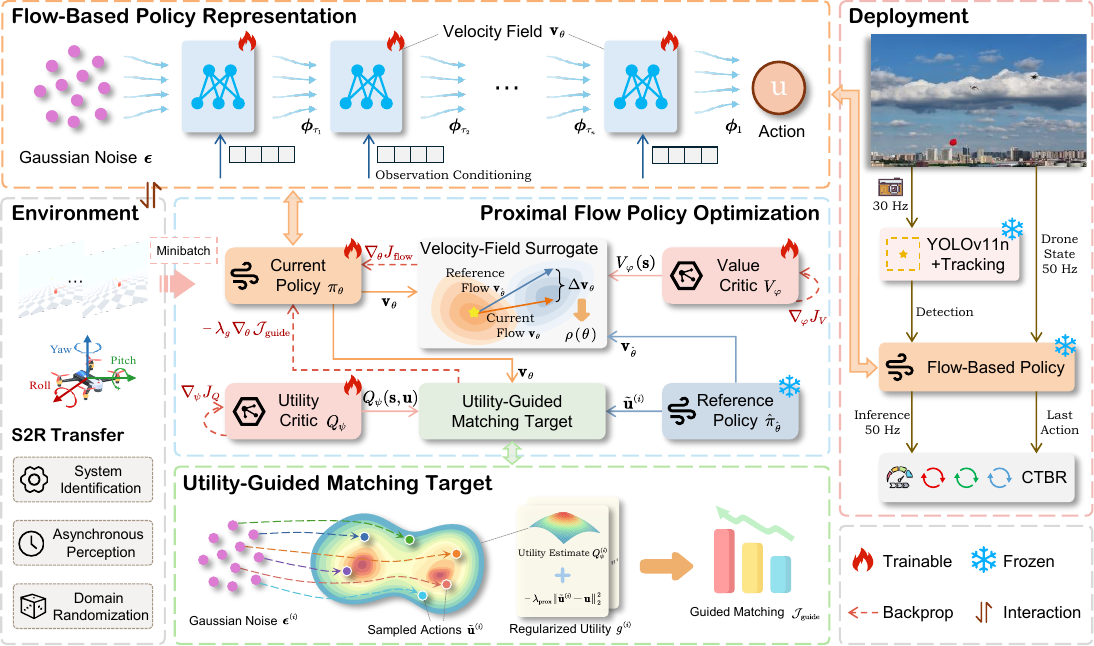}}
{\fbox{\parbox[c][0.18\textheight][c]{0.92\textwidth}{\centering Overview figure placeholder}}}
\caption{Overview of the proposed Proximal Utility-Guided Flow
Optimization (PUFO) framework.
In the flow-based policy representation, a conditional continuous
normalizing flow (CNF) transforms Gaussian noise into actions by
integrating a velocity field.
During training, proximal flow policy optimization combines
a velocity-field surrogate with a utility-guided matching
objective, where utility estimates and behavioral proximity
determine the weights assigned to actions sampled from a
reference policy, while system identification, asynchronous
perception modeling, and domain randomization support sim-to-real
(S2R) transfer. During deployment, target detections from
YOLOv11n with tracking and onboard proprioceptive observations
are fed to the trained flow-based policy to directly generate
collective thrust and body-rate (CTBR) commands.}
\label{fig:method_overview}
\end{figure*}

\section{METHODOLOGY}
\label{sec:methodology}

In this section, we detail the proposed framework for
high-speed visual interception, including flow-based
policy representation, utility-guided matching target
construction, proximal flow policy optimization, and
S2R transfer.

\subsection{Overview}

We propose Proximal Utility-Guided Flow Optimization (PUFO),
a flow-based online RL framework for
high-speed visual interception.
As illustrated in Fig.~\ref{fig:method_overview}, PUFO adopts
a flow-based policy representation parameterized by a
conditional CNF that transforms
Gaussian noise into flow-generated actions conditioned on
onboard observations
(Section~\ref{sec:flow_policy_representation}).
To exploit the diversity of these generated actions, we sample
actions from a reference policy, evaluate them with an
action-conditioned utility critic and a behavioral proximity
penalty, and prioritize them by their regularized utility to
construct matching targets
(Section~\ref{sec:value_utility_estimation}).
During optimization, this utility-guided matching objective is
combined with a velocity-field proximal surrogate to jointly
update the flow policy and both critics from rollout
trajectories
(Section~\ref{sec:proximal_utility_guided_policy_optimization}).
To bridge the sim-to-real (S2R) gap, we incorporate system
identification, asynchronous perception modeling, and domain
randomization in simulation
(Section~\ref{sec:training_sim_to_real_transfer}), followed by
the theoretical justification in
Section~\ref{sec:summary_theoretical_justification}.
At deployment, visual measurements extracted using
YOLOv11n~\cite{yolo11_ultralytics} with lightweight tracking
are combined with onboard proprioceptive observations and fed
directly to the trained policy to generate control commands.

\subsection{Flow-Based Policy Representation}
\label{sec:flow_policy_representation}

To represent diverse control choices under partial visual
observations, we parameterize the interception policy as a
conditional CNF~\cite{chen2018neuralode}.
The CNF defines a
flow map
$\boldsymbol{\phi}_{\tau}(\boldsymbol{\epsilon}_t;\mathbf{o}_t)$ that
transports Gaussian noise
$\boldsymbol{\epsilon}_t\sim\mathcal{N}(\mathbf{0},\mathbf{I})$ to an action
through
integration of a learnable, time-dependent velocity field $\mathbf{v}_{\theta}$
via the following ordinary differential equation~\cite{lipman2023flow}:
\begin{equation}
\begin{aligned}
\frac{d}{d\tau}
\boldsymbol{\phi}_{\tau}
(\boldsymbol{\epsilon}_t;\mathbf{o}_t)
&=
\mathbf{v}_{\theta}
\left(
\boldsymbol{\phi}_{\tau}
(\boldsymbol{\epsilon}_t;\mathbf{o}_t),
\tau,
\mathbf{o}_t
\right),\\
\boldsymbol{\phi}_{0}
(\boldsymbol{\epsilon}_t;\mathbf{o}_t)
&=
\boldsymbol{\epsilon}_t,
\end{aligned}
\label{eq:flow_policy_ode}
\end{equation} 
where $\tau\in[0,1]$ denotes the flow time. The terminal flow map
transforms the source noise into a flow-generated action:
\begin{equation}
\hat{\mathbf{u}}_t
=
\boldsymbol{\phi}_1(\boldsymbol{\epsilon}_t;\mathbf{o}_t).
\label{eq:flow_prior}
\end{equation}
During training, we augment $\hat{\mathbf{u}}_t$ with a Gaussian
perturbation to encourage exploration~\cite{wang2024diffusion}:
\begin{equation}
\mathbf{u}_t
=
\hat{\mathbf{u}}_t
+
\boldsymbol{\eta}_t,
\quad
\boldsymbol{\eta}_t
\sim
\mathcal{N}(\mathbf{0},\boldsymbol{\Sigma}_\theta),
\label{eq:flow_exploration}
\end{equation}
where $\boldsymbol{\Sigma}_\theta$ is a learnable diagonal covariance that
controls the exploration scale. Marginalizing the conditional Gaussian
policy over the source noise yields
\begin{equation}
\begin{aligned}
\pi_\theta(\mathbf{u}_t|\mathbf{o}_t)
&=
\int
\pi_\theta(\mathbf{u}_t|\boldsymbol{\epsilon}_t,\mathbf{o}_t)
\,
\mathcal{N}(\boldsymbol{\epsilon}_t;\mathbf{0},\mathbf{I})
\,d\boldsymbol{\epsilon}_t,\\
\pi_\theta(\mathbf{u}_t|\boldsymbol{\epsilon}_t,\mathbf{o}_t)
&=
\mathcal{N}\bigl(
\mathbf{u}_t;
\boldsymbol{\phi}_1(\boldsymbol{\epsilon}_t;\mathbf{o}_t),
\boldsymbol{\Sigma}_\theta
\bigr).
\end{aligned}
\label{eq:flow_policy_density}
\end{equation}
The resulting policy is a continuous mixture of Gaussians over the terminal flow map and can represent a multimodal marginal distribution while maintaining exploration around the flow-generated actions.

\subsection{Utility-Guided Matching Target Construction}
\label{sec:value_utility_estimation}

Flow-based policies offer a flexible representation of the
action distribution, capturing diverse actions for a given
observation~\cite{gao2026flowrl}.
Beyond stochastic exploration, we prioritize these generated
actions by their regularized utility to construct matching
targets for policy learning.

\subsubsection{Regularized Utility Evaluation}

For each observation in a training minibatch, we draw $K$
source noises
$\boldsymbol{\epsilon}_{t}^{(i)}
\sim\mathcal{N}(\mathbf{0},\mathbf{I})$
and generate sampled actions
$\tilde{\mathbf{u}}_{t}^{(i)}
=
\hat{\boldsymbol{\phi}}_{1,\hat{\theta}}
(\boldsymbol{\epsilon}_{t}^{(i)};\mathbf{o}_t)$
via the terminal flow map of the reference policy.
Since these sampled actions share the same state $\mathbf{s}_t$,
we introduce an action-conditioned utility critic $Q_{\psi}$
to evaluate the expected return of each state--action pair.
Trained on rollout transitions, $Q_{\psi}$ is optimized by
maximizing
\begin{equation}
\mathcal{J}_{Q}(\psi)
=
-\mathbb{E}_{t}
\left[
\left(
Q_{\psi}(\mathbf{s}_t,\mathbf{u}_t)-\hat{U}_{t}^{Q}
\right)^2
\right],
\label{eq:q_objective}
\end{equation}
where $\hat{U}_{t}^{Q}=R_t+\gamma V_{\varphi}(\mathbf{s}_{t+1})$
denotes the one-step bootstrapped return target and $V_{\varphi}$
denotes the value critic.
We further incorporate a behavioral proximity penalty to
constrain deviations from the executed rollout action.
Accordingly, the regularized utility of each sampled action
is defined as
\begin{equation}
g_t^{(i)}
=
Q_{\psi}
\left(
\mathbf{s}_t,
\tilde{\mathbf{u}}_{t}^{(i)}
\right)
-
\lambda_{\mathrm{prox}}
\left\|
\tilde{\mathbf{u}}_{t}^{(i)}
-
\mathbf{u}_t
\right\|_{2}^{2},
\label{eq:regularized_utility_score}
\end{equation}
where $\lambda_{\mathrm{prox}}$ controls the penalty strength.

\subsubsection{Utility-Guided Matching Objective}

To favor higher regularized utility while
discouraging excessive weight concentration, we compute the
guidance weights $\alpha_t^{(i)}$ via temperature-scaled
softmax normalization~\cite{geist2019theory}, corresponding
to a KL-regularized weighting over the sampled actions:
\begin{equation}
\begin{aligned}
\alpha_t^{(i)}
&=
\frac{
\exp\left((g_t^{(i)}-\bar{g}_t)/\beta_g\right)
}{
\sum_{j=1}^{K}
\exp\left((g_t^{(j)}-\bar{g}_t)/\beta_g\right)
},\\
\bar{g}_t
&=
\frac{1}{K}
\sum_{j=1}^{K}g_t^{(j)},
\end{aligned}
\label{eq:guidance_weight}
\end{equation}
where $\beta_g$ is a temperature coefficient that controls
the sharpness of the weighting.

To construct the matching target for each sampled action,
we sample a flow time $\tau\sim\mathcal{U}(0,1)$ and define
$\boldsymbol{\xi}_{t,\tau}^{(i)}
=
(1-\tau)\boldsymbol{\epsilon}_{t}^{(i)}
+
\tau\tilde{\mathbf{u}}_{t}^{(i)}$
as the interpolation point between $\boldsymbol{\epsilon}_{t}^{(i)}$
and $\tilde{\mathbf{u}}_{t}^{(i)}$~\cite{liu2023flow}.
The rectified-flow target velocity along this path is
$\mathbf{v}_{t}^{\star(i)}
=
\tilde{\mathbf{u}}_{t}^{(i)}
-
\boldsymbol{\epsilon}_{t}^{(i)}$.
Weighting these matching targets by $\alpha_t^{(i)}$ yields
the utility-guided matching objective:
\begin{equation}
\mathcal{J}_{\mathrm{guide}}(\theta)
=
\mathbb{E}_{t}
\left[
\sum_{i=1}^{K}
\alpha_t^{(i)}
\mathbb{E}_{\tau}
\left[
\left\|
\mathbf{v}_{\theta}
\left(
\boldsymbol{\xi}_{t,\tau}^{(i)},
\tau,
\mathbf{o}_t
\right)
-
\mathbf{v}_{t}^{\star(i)}
\right\|_{2}^{2}
\right]
\right].
\label{eq:guided_matching_loss}
\end{equation}
The guided matching term steers the velocity field toward
actions with higher regularized utility during training,
without affecting the selection of rollout actions.

\subsection{Proximal Flow Policy Optimization}
\label{sec:proximal_utility_guided_policy_optimization}

We optimize the flow policy by combining a velocity-field
proximal surrogate for policy improvement with the
utility-guided matching objective in
\eqref{eq:guided_matching_loss}, jointly updating the policy
and critics from the collected rollout trajectories.

\subsubsection{Velocity-Field Surrogate}

Standard proximal policy updates rely on the probability ratio
between the current policy and the reference policy to bound
policy deviations. For the flow-based policy, however,
evaluating this ratio is expensive. The action density is
defined through a continuous transformation, and computing
the ratio requires integrating the flow divergence along the
full sampling path via the instantaneous change of variables
formula. This makes a direct application of the standard
surrogate computationally prohibitive and numerically sensitive.

To avoid evaluating the marginal action density, we approximate
the policy ratio with a local surrogate based on the
velocity-field discrepancy~\cite{yang2026policyflow}. With $\boldsymbol{\phi}_{1,\theta}(\boldsymbol{\epsilon}_t;\mathbf{o}_t)$
and
$\hat{\boldsymbol{\phi}}_{1,\hat{\theta}}
(\boldsymbol{\epsilon}_t;\mathbf{o}_t)$
denoting the terminal flow maps of the current and
reference policies, the surrogate ratio is
given by
\begin{equation}
\begin{aligned}
\rho_t(\theta) 
&=
\frac{
\pi_{\theta}(\mathbf{u}_t|\boldsymbol{\epsilon}_t,\mathbf{o}_t)
}{
\hat{\pi}_{\hat{\theta}}(\mathbf{u}_t|\boldsymbol{\epsilon}_t,\mathbf{o}_t) 
}
=
\frac{
\mathcal{N}\!\left(
\mathbf{u}_t;
\boldsymbol{\phi}_{1,\theta}
(\boldsymbol{\epsilon}_t;\mathbf{o}_t),
\boldsymbol{\Sigma}_{\theta}
\right)
}{
\mathcal{N}\!\left(
\mathbf{u}_t;
\hat{\boldsymbol{\phi}}_{1,\hat{\theta}}
(\boldsymbol{\epsilon}_t;\mathbf{o}_t),
\boldsymbol{\Sigma}_{\hat{\theta}}
\right)
} \\
&\approx
\frac{
\mathcal{N}\!\left(
\mathbf{u}_t-\hat{\boldsymbol{\phi}}_{1,\hat{\theta}}
(\boldsymbol{\epsilon}_t;\mathbf{o}_t);
\Delta\mathbf{v}_{\theta,t},
\boldsymbol{\Sigma}_{\theta}
\right)
}{
\mathcal{N}\!\left(
\mathbf{u}_t-\hat{\boldsymbol{\phi}}_{1,\hat{\theta}}
(\boldsymbol{\epsilon}_t;\mathbf{o}_t);
\mathbf{0},
\boldsymbol{\Sigma}_{\hat{\theta}}
\right)
},
\end{aligned}
\label{eq:flow_surrogate_ratio}
\end{equation}
where
$\Delta\mathbf{v}_{\theta,t}
=
\mathbf{v}_{\theta}(\boldsymbol{\xi}_{t,\tau},\tau,\mathbf{o}_t)
-
\mathbf{v}_{\hat{\theta}}(\boldsymbol{\xi}_{t,\tau},\tau,\mathbf{o}_t)$
is computed at a sampled flow time
$\tau\sim\mathcal{U}(0,1)$, with
$\boldsymbol{\xi}_{t,\tau}
=
(1-\tau)\boldsymbol{\epsilon}_t
+
\tau\hat{\boldsymbol{\phi}}_{1,\hat{\theta}}
(\boldsymbol{\epsilon}_t;\mathbf{o}_t)$
representing the interpolation point along the reference flow
path. We then optimize the flow policy with
a PPO-style clipped surrogate~\cite{schulman2017proximal}:
\begin{equation}
\mathcal{J}_{\mathrm{flow}}(\theta)
=
\mathbb{E}_{t}\!
\left[
\min\!\left(
\rho_t(\theta)\hat{A}_t,
\operatorname{clip}\!
\left(
\rho_t(\theta),
1-\kappa,
1+\kappa
\right)
\hat{A}_t
\right)
\right],
\label{eq:flow_clipped_objective}
\end{equation}
where $\kappa$ is the clipping range, and the advantage
estimate $\hat{A}_t$ is computed from rollout trajectories
using generalized advantage estimation (GAE):
\begin{equation}
\begin{aligned}
\hat{A}_t
&=
\sum_{\ell=0}^{H-t-1}
(\gamma\lambda)^{\ell}\delta_{t+\ell},\\
\delta_t
&=
R_t+\gamma V_{\varphi}(\mathbf{s}_{t+1})
-V_{\varphi}(\mathbf{s}_t),
\end{aligned}
\label{eq:gae}
\end{equation}
where $\delta_t$ is the temporal-difference residual, $\lambda$
is the GAE parameter, $V_{\varphi}$ is the value critic, and
$H$ is the rollout length.

\subsubsection{Training Objectives}

Combining the proximal surrogate in
\eqref{eq:flow_clipped_objective} with the utility-guided
matching objective in \eqref{eq:guided_matching_loss}, the
flow policy is trained by maximizing
\begin{equation}
\mathcal{J}_{\pi}(\theta)
=
\mathcal{J}_{\mathrm{flow}}(\theta)
-
\lambda_g
\mathcal{J}_{\mathrm{guide}}(\theta)
+
\lambda_e
\mathcal{H}_{\theta},
\label{eq:actor_training_objective}
\end{equation}
where $\mathcal{H}_{\theta}$ is the entropy bonus, and
$\lambda_g$ and $\lambda_e$ weight the guided matching and
entropy terms, respectively.

Both critics are trained on the same rollout transitions.
Using the advantage estimate in \eqref{eq:gae}, the return
target is defined as
$\hat{U}_t=\hat{A}_t+V_{\varphi}(\mathbf{s}_t)$, where the
value prediction is obtained during rollout collection.
The value critic $V_{\varphi}$ is optimized by maximizing
\begin{equation}
\mathcal{J}_{V}(\varphi)
=
-\mathbb{E}_{t}
\left[
\left(
V_{\varphi}(\mathbf{s}_t)-\hat{U}_t
\right)^2
\right].
\label{eq:value_objective}
\end{equation}
To stabilize value estimation, we update the value critic more
frequently than the policy~\cite{as2026matters}, while the
utility critic $Q_{\psi}$ is updated concurrently via
\eqref{eq:q_objective}.

\subsubsection{Algorithm Summary}

Algorithm~\ref{alg:pug_flow} summarizes the training procedure of
PUFO.
At each iteration, we freeze the reference policy and collect rollout
transitions to compute advantage estimates and value targets.
During minibatch optimization, the reference flow generates sampled actions,
and their regularized utilities determine the matching weights.
We update the policy by maximizing the joint objective in
\eqref{eq:actor_training_objective} and train both critics on the same
rollout transitions, performing $N_V$ value-critic updates per policy update.

\begin{algorithm}[!t]
\caption{Training of PUFO}
\label{alg:pug_flow}
\newcommand{\AlignedState}[1]{\State\parbox[t]{\dimexpr\linewidth-\csname ALG@thistlm\endcsname\relax}{\strut #1\strut}}
\begin{algorithmic}[1]
\renewcommand{\algorithmicrequire}{\textbf{Input:}}
\renewcommand{\algorithmicensure}{\textbf{Output:}}
\Require Maximum training steps $N_{\max}$, parallel environments $N_{\mathrm{env}}$, value-critic updates per policy update $N_V$, rollout length $H$, number of sampled actions $K$, optimization epochs $E$, minibatches per epoch $M$
\Ensure Trained flow policy $\pi_\theta$
\AlignedState{Initialize flow-based policy $\pi_\theta$, value critic $V_\varphi$, and utility critic $Q_\psi$}
\AlignedState{Initialize training-step counter $n_{\mathrm{step}}\gets 0$}
\While{$n_{\mathrm{step}}<N_{\max}$}
    \AlignedState{Freeze reference policy: $\hat{\theta}\gets\theta$}
    \AlignedState{Initialize rollout buffer $\mathcal{D}\gets\emptyset$}
    \For{$t=0,\ldots,H-1$}
        \AlignedState{Obtain observation $\mathbf{o}_t$ and privileged state $\mathbf{s}_t$}
        \AlignedState{Sample $\boldsymbol{\epsilon}_t\sim\mathcal{N}(\mathbf{0},\mathbf{I})$ and generate flow-generated action $\hat{\mathbf{u}}_t$ using \eqref{eq:flow_policy_ode}--\eqref{eq:flow_prior}}
        \AlignedState{Sample rollout action $\mathbf{u}_t$ using \eqref{eq:flow_exploration}}
        \AlignedState{Execute $\mathbf{u}_t$ in parallel environments; obtain reward $R_t$, next state $\mathbf{s}_{t+1}$, and termination flag $d_t$}
        \AlignedState{$n_{\mathrm{step}}\gets n_{\mathrm{step}}+N_{\mathrm{env}}$}
        \AlignedState{Store $(\mathbf{o}_t,\mathbf{s}_t,\mathbf{u}_t,R_t,\mathbf{s}_{t+1},d_t,\boldsymbol{\epsilon}_t,\hat{\mathbf{u}}_t)$ in $\mathcal{D}$}
        \AlignedState{Reset terminated environments}
    \EndFor
    \AlignedState{Compute advantages $\hat{A}_t$ using \eqref{eq:gae} and return targets $\hat{U}_t$}
    \For{$e=1,\ldots,E$}
        \AlignedState{Shuffle $\mathcal{D}$ into $M$ minibatches}
        \For{each minibatch}
            \AlignedState{Sample flow times $\tau\sim\mathcal{U}(0,1)$ and compute $\rho_t(\theta)$ and $\mathcal{J}_{\mathrm{flow}}$ using \eqref{eq:flow_surrogate_ratio}--\eqref{eq:flow_clipped_objective}}
            \AlignedState{Sample $K$ actions $\tilde{\mathbf{u}}_t^{(i)}$ per observation from the frozen reference flow}
            \AlignedState{Compute regularized utilities $g_t^{(i)}$ and weights $\alpha_t^{(i)}$ using \eqref{eq:regularized_utility_score}--\eqref{eq:guidance_weight}}
            \AlignedState{Sample flow times $\tau\sim\mathcal{U}(0,1)$ and compute $\mathcal{J}_{\mathrm{guide}}$ using \eqref{eq:guided_matching_loss}}
            \AlignedState{Update $\theta$ by maximizing \eqref{eq:actor_training_objective}}
            \AlignedState{Update $\varphi$ for $N_V$ steps by maximizing \eqref{eq:value_objective}}
            \AlignedState{Update $\psi$ by maximizing \eqref{eq:q_objective}}
        \EndFor
    \EndFor
\EndWhile
\end{algorithmic}
\end{algorithm}

\subsection{Sim-to-Real Transfer}
\label{sec:training_sim_to_real_transfer}

To narrow the S2R gap, we integrate system
identification, asynchronous perception modeling, and
domain randomization into the PUFO training framework,
enabling zero-shot deployment of the learned policy.

\subsubsection{System Identification}

We identify the parameters of the quadrotor dynamics in
\eqref{eq:quad_full_dynamics} using physical measurements
and real-world flight data.
Physical measurements characterize the inertial properties
of the platform, including the mass $m$ and inertia
matrix $\mathbf{J}$.
The thrust-model coefficients in \eqref{eq:thrust_mapping},
the motor time constant $\tau_m$ in
\eqref{eq:quad_full_dynamics}, and the drag coefficients
in \eqref{eq:aerodynamic_drag} are identified from
flight data~\cite{eschmann2024data}.
The resulting parameterization defines the nominal
dynamics model for policy training.

\subsubsection{Asynchronous Perception and Control}

To reflect the timing of onboard perception and control,
we model asynchronous visual feedback during policy training.
The simulated camera uses a $640 \times 480$ image plane
with a $90^\circ$ horizontal FOV.
The camera operates at a nominal rate of $30$~Hz,
while the policy generates control commands at $50$~Hz.
Image acquisition and policy execution are scheduled
asynchronously, with detection results becoming available
after the processing latency in \eqref{eq:detection_latency}.
The policy integrates the latest available visual feedback
with current proprioceptive observations at the control
rate, thereby decoupling action generation from the timing
of detection updates.

\subsubsection{Domain Randomization}

We introduce domain randomization during policy training
to account for residual modeling errors and variations
in operating conditions~\cite{chen2025matters,sun2026e2e}.
Specifically, we vary the thrust-model coefficients in
\eqref{eq:thrust_mapping} to represent propulsion uncertainty,
and randomize the drag coefficients and wind velocity in
\eqref{eq:aerodynamic_drag} to account for aerodynamic
uncertainty and external disturbances.
For visual perception, we perturb the target center and
bounding-box scale according to
\eqref{eq:detection_perturbation} and vary the probabilities
of missed and spurious detections across training episodes.
We also randomize the image acquisition intervals and
the detection latency $\delta_k^{\mathrm{det}}$ in
\eqref{eq:detection_latency} to represent variations in
the timing of visual feedback.
These variations expose the policy to a range of dynamical
and perceptual conditions during training to improve its
tolerance to model mismatch, perception errors, and
timing uncertainty during deployment.

\subsection{Theoretical Justification}
\label{sec:summary_theoretical_justification}
\label{sec:theoretical_justification}

The guidance weights in \eqref{eq:guidance_weight} admit an exact
KL-regularized optimization interpretation over the sampled actions.
We further relate the weighted matching objective to action
endpoint errors under the continuous flow model in \eqref{eq:flow_policy_ode}.

\begin{proposition}[Utility weighting]
\label{prop:utility_weighting}
For a fixed rollout context and sampled actions, let
$\boldsymbol{\alpha}_t=(\alpha_t^{(1)},\ldots,\alpha_t^{(K)})^\top$
and $\mathbf{b}=K^{-1}\mathbf{1}$.
For finite regularized utilities and $\beta_g>0$, the weights in \eqref{eq:guidance_weight}
uniquely solve
\begin{equation}
\boldsymbol{\alpha}_t
=
\operatorname*{arg\,max}_{\mathbf{w}\in\Delta_K}
\left\{
\sum_{i=1}^{K}w_i g_t^{(i)}
-\beta_g D_{\mathrm{KL}}(\mathbf{w}\|\mathbf{b})
\right\},
\label{eq:utility_variational}
\end{equation}
where $\Delta_K$ is the probability simplex. Moreover,
\begin{equation}
\begin{aligned}
&\sum_{i=1}^{K}
\left(\alpha_t^{(i)}-\frac{1}{K}\right)g_t^{(i)}
\\
&\quad=
\beta_g\left[
D_{\mathrm{KL}}(\boldsymbol{\alpha}_t\|\mathbf{b})
+
D_{\mathrm{KL}}(\mathbf{b}\|\boldsymbol{\alpha}_t)
\right]\geq0.
\end{aligned}
\label{eq:regularized_score_gain}
\end{equation}
\end{proposition}

\begin{IEEEproof}
The objective in \eqref{eq:utility_variational} is strictly concave
in $\mathbf{w}$, and its normalized stationary solution is
$\boldsymbol{\alpha}_t$ in \eqref{eq:guidance_weight}; subtracting
$\bar g_t$ leaves the weights unchanged.
Furthermore, $g_t^{(i)}=\beta_g\log\alpha_t^{(i)}+C_t$, where
$C_t$ is independent of $i$.
Substituting this identity and using
$\sum_i(\alpha_t^{(i)}-1/K)=0$ gives
\eqref{eq:regularized_score_gain}.
\end{IEEEproof}

The weighted average regularized utility is therefore no smaller
than under uniform weighting over the same sampled actions.
This result concerns the regularized utility in \eqref{eq:regularized_utility_score},
which balances estimated utility against behavioral proximity.
In \eqref{eq:guided_matching_loss}, the resulting weights place greater
emphasis on matching sampled actions with higher regularized utility.

To connect velocity fitting with the resulting flow-generated actions, write
$T_\theta(\boldsymbol{\epsilon};\mathbf{o})
=\boldsymbol{\phi}_{1,\theta}(\boldsymbol{\epsilon};\mathbf{o})$
for the terminal flow map.
Let $\ell_t(\theta)$ denote the weighted expectation inside
$\mathbb{E}_t$ in \eqref{eq:guided_matching_loss} for a fixed
rollout context and its sampled noise--action pairs.

\begin{proposition}[Weighted endpoint consistency]
\label{prop:weighted_endpoint}
For the fixed context and sampled pairs, suppose
$\mathbf{v}_\theta(\cdot,\tau,\mathbf{o}_t)$ is continuous in
$\tau$ and $L$-Lipschitz in its spatial argument, uniformly over
$\tau\in[0,1]$, with $L\geq0$. Then
\begin{equation}
\sum_{i=1}^{K}\alpha_t^{(i)}
\left\|
T_\theta(\boldsymbol{\epsilon}_t^{(i)};\mathbf{o}_t)
-\tilde{\mathbf{u}}_t^{(i)}
\right\|_2^2
\leq c_L\ell_t(\theta),
\label{eq:weighted_endpoint_bound}
\end{equation}
where $c_L=(e^{2L}-1)/(2L)$ for $L>0$, and $c_0=1$.
\end{proposition}

\begin{IEEEproof}
Let $\mathbf{y}_i(\tau)
=\boldsymbol{\phi}_{\tau,\theta}
(\boldsymbol{\epsilon}_t^{(i)};\mathbf{o}_t)$ and define
the matching residual
$\mathbf{r}_i(\tau)
=\mathbf{v}_\theta(\boldsymbol{\xi}_{t,\tau}^{(i)},\tau,\mathbf{o}_t)
-\mathbf{v}_t^{\star(i)}$.
The shared source gives
$\mathbf{y}_i(0)=\boldsymbol{\xi}_{t,0}^{(i)}
=\boldsymbol{\epsilon}_t^{(i)}$, while
$\partial_\tau\boldsymbol{\xi}_{t,\tau}^{(i)}
=\mathbf{v}_t^{\star(i)}$.
The Lipschitz condition, Gr\"onwall's inequality, and
Cauchy--Schwarz yield
\begin{equation}
\begin{aligned}
&\left\|
T_\theta(\boldsymbol{\epsilon}_t^{(i)};\mathbf{o}_t)
-\tilde{\mathbf{u}}_t^{(i)}
\right\|_2^2
\\
&\quad\leq
\left(\int_0^1e^{L(1-\tau)}
\|\mathbf{r}_i(\tau)\|_2\,d\tau\right)^2
\\
&\quad\leq
c_L\int_0^1\|\mathbf{r}_i(\tau)\|_2^2\,d\tau.
\end{aligned}
\label{eq:endpoint_residual_bound}
\end{equation}
Multiplying by $\alpha_t^{(i)}$ and summing over $i$ yields
\eqref{eq:weighted_endpoint_bound}, since $\tau\sim\mathcal{U}(0,1)$.
\end{IEEEproof}

We use an MLP with ELU activations and continuous time
embeddings to parameterize the velocity field.
Since ELU is Lipschitz continuous and affine layers with
finite weights have finite operator norms, this
parameterization satisfies the conditions of
Proposition~\ref{prop:weighted_endpoint}.
For a given total matching loss and any $\alpha_t^{(i)}>0$,
the individual squared endpoint error is at most
$c_L\ell_t(\theta)/\alpha_t^{(i)}$.
Higher-weight actions therefore have tighter endpoint error
bounds within the same loss budget.
Together, the two propositions connect regularized utility
weighting to the fitting constraints on the flow-generated
actions.

\begin{figure*}[!b]
\centering
\includegraphics[width=\textwidth]{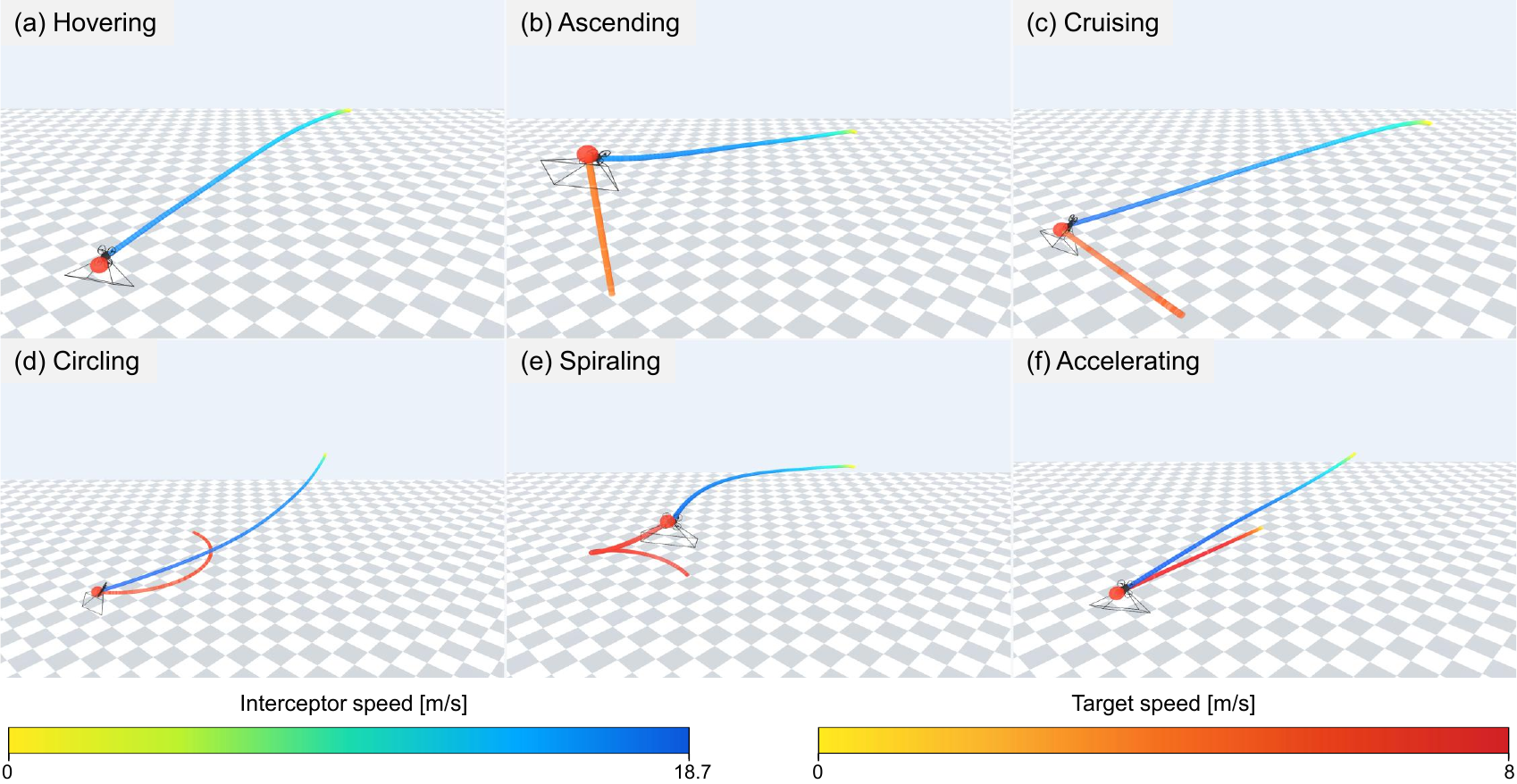}
\caption{Visualization of target motion modes for training and evaluation.
(a)--(c) show in-distribution motions
({\fontfamily{cmr}\selectfont Hovering},
{\fontfamily{cmr}\selectfont Ascending}, and
{\fontfamily{cmr}\selectfont Cruising}) included during training,
whereas (d)--(f) show out-of-distribution motions
({\fontfamily{cmr}\selectfont Circling},
{\fontfamily{cmr}\selectfont Spiraling}, and
{\fontfamily{cmr}\selectfont Accelerating}) unseen during training.}
\label{fig:id_ood_trajectory_speed}
\end{figure*}

\section{Simulation Experiments}
\label{sec:experiments}

In this section, we evaluate PUFO through simulation
experiments. Comparative evaluations assess its interception
performance and generalization to unseen target motions,
while ablation studies examine the contributions of
its key components.

\subsection{Experimental Setup and Implementation Details}

We construct a simulation environment that incorporates the
quadrotor dynamics and visual measurement models described in
Section~\ref{sec:system_model} with a Genesis-based visual
interface~\cite{genesis2026genesisworld}.

\subsubsection{Experimental Setup}

The quadrotor dynamics are updated using a fourth-order
Runge--Kutta (RK4) scheme, and image-plane target detections
for parallel rollouts are generated through calibrated
geometric projection without running a learned detector.
During training, target motions are sampled from three
in-distribution (ID) modes ({\fontfamily{cmr}\selectfont Hovering},
{\fontfamily{cmr}\selectfont Ascending}, and
{\fontfamily{cmr}\selectfont Cruising}), as shown in
Fig.~\ref{fig:id_ood_trajectory_speed}(a)--(c).
Each training episode is initialized by sampling the target
position relative to the interceptor in the interceptor
body frame, denoted by
$\mathbf{r}_{T,0}^{B}
=[r_{x,0}^{B},r_{y,0}^{B},r_{z,0}^{B}]^{\top}$, where
$r_{x,0}^{B}\sim\mathcal{U}(20,60)\,\mathrm{m}$,
$r_{y,0}^{B}\sim\mathcal{U}(-10,10)\,\mathrm{m}$, and
$r_{z,0}^{B}\sim\mathcal{U}(-15,-5)\,\mathrm{m}$.

\subsubsection{Implementation Details}

For policy training, we use $1024$ parallel environments with
a rollout length of $24$ steps per environment.
The flow velocity network uses a $64$-dimensional
conditioning embedding and three hidden layers with
$256$, $256$, and $128$ neurons, respectively,
with ELU activations.
The value critic $V_{\varphi}$ and utility critic
$Q_{\psi}$ are implemented as MLPs with hidden layers
of $256$ and $128$ neurons.
The flow is integrated using $10$ steps during both
training and inference.
All three networks are optimized using AdamW with
a weight decay of $10^{-5}$.
The policy learning rate is initialized to
$3\times10^{-4}$ and adjusted using an adaptive KL
schedule, whereas both critics use a fixed learning
rate of $5\times10^{-4}$.
We set the discount factor to $\gamma=0.99$,
the GAE parameter to $\lambda=0.95$, and the clipping
range to $\kappa=0.2$.
Each rollout batch is optimized over $5$ epochs with
$16$ minibatches per epoch, and the value critic is
updated twice per policy update.
For utility-guided matching, we sample $K=8$
actions from the terminal flow map of the reference policy
and set $\beta_g=0.7$ and $\lambda_g=0.003$.

\subsection{Performance Metrics and Baselines}

We systematically benchmark PUFO across six target motion
modes, comprising the three ID modes seen during training and
three unseen out-of-distribution (OOD) modes
({\fontfamily{cmr}\selectfont Circling},
{\fontfamily{cmr}\selectfont Spiraling}, and
{\fontfamily{cmr}\selectfont Accelerating}), as visualized in
Fig.~\ref{fig:id_ood_trajectory_speed} and detailed in
Table~\ref{tab:testing_motion_settings}.

\subsubsection{Performance Metrics}
We quantify interception performance using the following
six metrics:
\begin{itemize}
\item \textbf{Success rate (SR)}: the percentage of episodes in which the
interceptor strikes the target.
\item \textbf{Interception time (IT)}: the average elapsed time required
to complete interception.
\item \textbf{Terminal distance (TD)}: the Euclidean distance between the
interceptor and the target at the terminal instant.
\item \textbf{Terminal closing speed
(TCS)}: the closing speed along the
target direction at interception.
\item \textbf{Line-of-sight tracking error (LTE)}: the average tracking error
between the target  line-of-sight direction and the camera optical axis during
the task, defined as
$\mathrm{LTE}=\frac{1}{N}\sum_{t=1}^{N}\|\mathbf{e}_{n,t}^{B}\|_2$,
where $\mathbf{e}_{n,t}^{B}$ is the body-frame LOS error vector given in
\eqref{eq:los_error}, and $N$ is the number of evaluated time steps. 
\item \textbf{Terminal maneuver quality (TMQ)}: the terminal maneuver score
given by $q_{\mathrm{safe},t}$, which evaluates dynamic feasibility at
interception.
\end{itemize}
SR is computed over all attempts, whereas the remaining metrics
are averaged only over successful interceptions.

\subsubsection{Baselines}

To assess the effectiveness of PUFO, we compare it
with four learning-based baselines and a model-based
visual-servoing controller:
\begin{itemize}
\item \textbf{PPO}~\cite{schulman2017proximal}: a standard
proximal policy gradient method.

\item \textbf{TACO}~\cite{yin2025taco}: a reinforcement
learning method for agile flight control.

\item \textbf{FPO++}~\cite{yi2026flow}: a flow-based policy
optimization method that constructs a surrogate objective
from conditional flow-matching losses.

\item \textbf{PolicyFlow}~\cite{yang2026policyflow}: a
CNF-based policy optimization method that approximates
policy ratios using velocity-field discrepancies
along interpolation paths.

\item \textbf{IBVS}~\cite{yang2025highspeed}: a
state-of-the-art model-based visual-servoing
controller for high-speed interception.
\end{itemize}
For a fair comparison, all learning-based methods are
trained in the same simulation environment under a
consistent training configuration, using the same target
motion modes and initialization settings.
These methods share identical observation and action
spaces and a common reward function.

\begin{table}[!t]
\centering
\caption{Target motion settings for interception evaluation.}
\label{tab:testing_motion_settings}
\footnotesize
\setlength{\tabcolsep}{3pt}
\begin{tabular}{@{}>{\raggedright\arraybackslash}m{0.13\columnwidth}
>{\raggedright\arraybackslash}m{0.27\columnwidth}
>{\raggedright\arraybackslash}m{0.50\columnwidth}@{}}
\toprule
Set & Mode & Parameter range \\
\midrule
\multirow{4}{*}{ID}
& {\fontfamily{cmr}\selectfont Hovering} & -- \\
& {\fontfamily{cmr}\selectfont Ascending} & $v_z\in[1.5,3.5]\,\mathrm{m/s}$ \\
& {\fontfamily{cmr}\selectfont Cruising}
& $v_x\in[2.0,5.0]$, $v_y\in[-2.5,2.5]$,
$v_z\in[0.0,2.0]\,\mathrm{m/s}$ \\
\midrule
\multirow{7}{*}{OOD}
& {\fontfamily{cmr}\selectfont Circling}
& $r_c\in[6.0,10.0]\,\mathrm{m}$,
$|\omega|\in[0.30,0.50]\,\mathrm{rad/s}$ \\
& {\fontfamily{cmr}\selectfont Spiraling}
& $r_c\in[5.0,8.0]\,\mathrm{m}$,
$|\omega|\in[0.30,0.45]\,\mathrm{rad/s}$,
$v_z\in[0.7,1.4]\,\mathrm{m/s}$ \\
& {\fontfamily{cmr}\selectfont Accelerating}
& $a_x\in[0.45,0.75]$, $a_y\in[-0.30,0.30]$,
$a_z\in[-0.10,0.25]\,\mathrm{m/s^2}$ \\
\midrule
\multicolumn{2}{@{}l}{Initial relative position}
& $r_{x,0}^{B}\in[35,55]\,\mathrm{m}$,
$r_{y,0}^{B}\in[-6,6]\,\mathrm{m}$,
$r_{z,0}^{B}\in[-12,-8]\,\mathrm{m}$ \\
\multicolumn{2}{@{}l}{Initial attitude}
& roll $=0^\circ$, pitch $=0^\circ$,
yaw $\in[0^\circ,360^\circ]$ \\
\bottomrule
\end{tabular}
\par\vspace{1mm}
\begin{minipage}{0.95\columnwidth}
\footnotesize
\emph{Note:} For {\fontfamily{cmr}\selectfont Circling} and
{\fontfamily{cmr}\selectfont Spiraling}, $r_c$ denotes the horizontal
trajectory radius and $|\omega|$ denotes the angular speed.
\end{minipage}
\end{table}

\subsection{Comparative Evaluation}

We compare the training performance of the learning-based
methods and evaluate interception performance under
both ID and OOD target motions.
We further analyze the action distributions of the learned
policies in representative interception scenarios.

\subsubsection{Training Results}

\begin{figure}[!t]
\centering
\includegraphics[width=\linewidth]{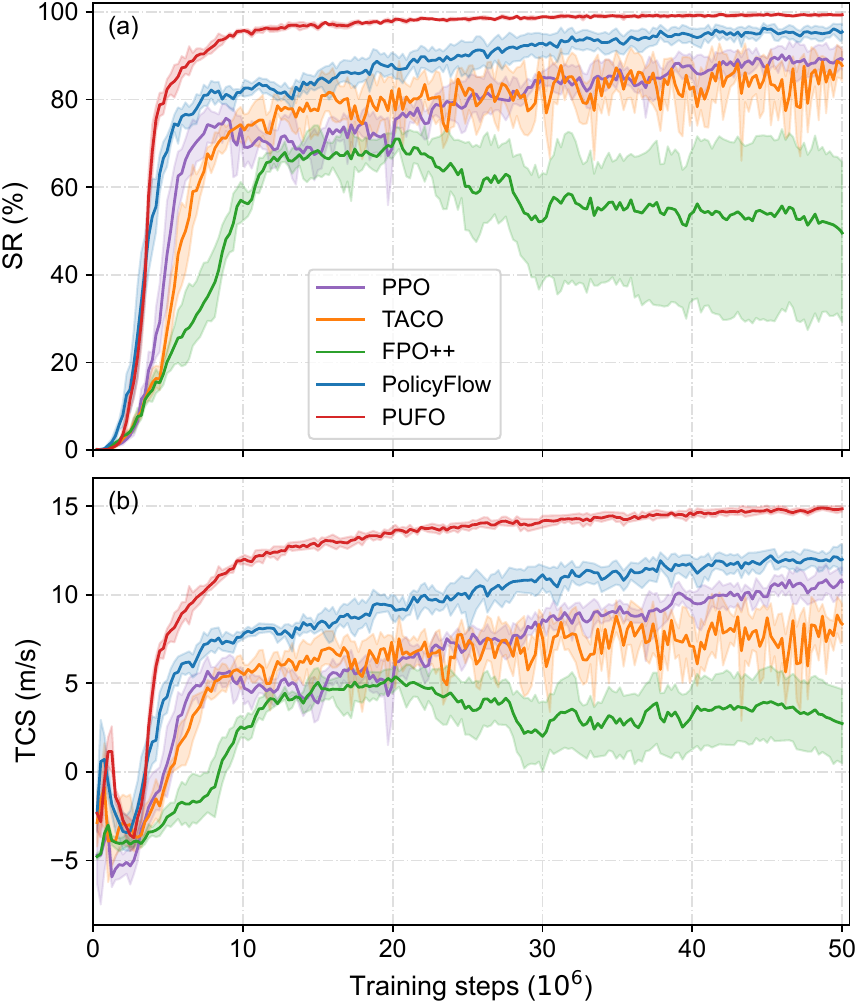}
\caption{Training performance of the five learning-based methods.
The upper and lower panels show success rate (SR) and terminal closing speed
(TCS), respectively. Curves are averaged over five random seeds, and
shaded regions indicate the variation across runs.}
\label{fig:training_performance}
\end{figure}

Fig.~\ref{fig:training_performance} shows the learning curves
of the five learning-based methods over $50\times10^{6}$
training steps in terms of SR and TCS.
PUFO achieves the fastest convergence, the highest final
performance, and the lowest variance on both metrics.
By $10\times10^{6}$ steps, PUFO already reaches over $95\%$ SR
and about $12\,\mathrm{m/s}$ TCS, after which its SR stays
close to $100\%$ while TCS continues rising to nearly
$15\,\mathrm{m/s}$.
Among the baselines, PolicyFlow outperforms PPO and TACO,
reaching roughly $95\%$ SR and $12\,\mathrm{m/s}$ TCS at
$50\times10^{6}$ steps, which reflects the benefit of
velocity-field surrogate updates.
Nevertheless, PUFO outperforms PolicyFlow by approximately
$3\,\mathrm{m/s}$ in final TCS while converging much earlier
in SR, reflecting the advantage of the proposed joint
optimization framework.
In contrast, FPO++ peaks at about $70\%$ SR and
$5\,\mathrm{m/s}$ TCS around $20\times10^{6}$ steps before
degrading to roughly $50\%$ SR and $3\,\mathrm{m/s}$ TCS with
large variance across runs, indicating that relying solely on
a conditional flow-matching surrogate is unstable for this
high-speed visual interception task.
These results support the effectiveness of PUFO in improving
interception performance.

\subsubsection{Testing Results}

We evaluate the six methods on the three ID target motion modes,
testing each method over $500$ episodes per mode with identical
task settings. During evaluation, the flow-based policies (FPO++,
PolicyFlow, and PUFO) adopt zero-sampling by fixing the source
noise to $\boldsymbol{\epsilon}=\mathbf{0}$ and propagating it
through the learned terminal flow map to obtain the action.

\begin{table}[!t]
\centering
\caption{Performance comparison of different methods under
in-distribution target motions. Results are reported as mean
$\pm$ standard deviation. Bold denotes the best mean results.}
\label{tab:testing_results_id}
\begingroup
\newcommand{\meanstd}[2]{#1{\tiny\,$\pm$\,#2}}
\scriptsize
\setlength{\tabcolsep}{2.0pt}
\renewcommand{\arraystretch}{1.12}
\resizebox{\columnwidth}{!}{%
\begin{tabular}{@{}cl*{6}{c}@{}}
\toprule
Mode & Method & SR (\%) $\uparrow$ & IT (s) $\downarrow$ & TD (m) $\downarrow$ & TCS (m/s) $\uparrow$ & LTE $\downarrow$ & TMQ $\uparrow$ \\
\midrule
 & IBVS & \meanstd{98.20}{1.75} & \meanstd{5.41}{0.06} & \meanstd{1.32}{0.01} & \meanstd{7.65}{0.25} & \meanstd{\textbf{0.33}}{0.00} & \meanstd{0.88}{0.01} \\
 & PPO & \meanstd{99.80}{0.63} & \meanstd{4.84}{0.12} & \meanstd{1.16}{0.03} & \meanstd{13.84}{1.26} & \meanstd{0.55}{0.02} & \meanstd{0.82}{0.06} \\
\multirow{2}{*}{{\fontfamily{cmr}\selectfont Hovering}} & TACO & \meanstd{93.80}{13.48} & \meanstd{4.95}{0.14} & \meanstd{1.22}{0.08} & \meanstd{11.43}{3.64} & \meanstd{0.49}{0.03} & \meanstd{0.85}{0.07} \\
 & FPO++ & \meanstd{31.80}{46.93} & \meanstd{5.76}{1.39} & \meanstd{1.29}{0.11} & \meanstd{8.15}{4.45} & \meanstd{0.43}{0.10} & \meanstd{0.70}{0.13} \\
 & PolicyFlow & \meanstd{100.00}{0.00} & \meanstd{4.86}{0.08} & \meanstd{1.16}{0.01} & \meanstd{13.88}{0.62} & \meanstd{0.50}{0.02} & \meanstd{0.88}{0.02} \\
 & \cellcolor{blue!8}\textbf{PUFO} & \cellcolor{blue!8}\meanstd{\textbf{100.00}}{0.00} & \cellcolor{blue!8}\meanstd{\textbf{4.71}}{0.10} & \cellcolor{blue!8}\meanstd{\textbf{1.14}}{0.02} & \cellcolor{blue!8}\meanstd{\textbf{15.56}}{0.48} & \cellcolor{blue!8}\meanstd{0.55}{0.03} & \cellcolor{blue!8}\meanstd{\textbf{0.89}}{0.02} \\
\midrule
 & IBVS & \meanstd{100.00}{0.00} & \meanstd{5.18}{0.05} & \meanstd{1.27}{0.02} & \meanstd{11.06}{0.10} & \meanstd{\textbf{0.32}}{0.00} & \meanstd{\textbf{0.94}}{0.00} \\
 & PPO & \meanstd{99.40}{1.90} & \meanstd{4.61}{0.12} & \meanstd{1.17}{0.03} & \meanstd{14.09}{1.56} & \meanstd{0.59}{0.02} & \meanstd{0.79}{0.07} \\
\multirow{2}{*}{{\fontfamily{cmr}\selectfont Ascending}} & TACO & \meanstd{97.20}{8.18} & \meanstd{4.70}{0.17} & \meanstd{1.20}{0.05} & \meanstd{12.32}{2.92} & \meanstd{0.53}{0.03} & \meanstd{0.82}{0.06} \\
 & FPO++ & \meanstd{47.40}{38.01} & \meanstd{6.03}{1.34} & \meanstd{1.28}{0.09} & \meanstd{7.45}{3.45} & \meanstd{0.48}{0.05} & \meanstd{0.69}{0.10} \\
 & PolicyFlow & \meanstd{100.00}{0.00} & \meanstd{4.48}{0.05} & \meanstd{1.15}{0.02} & \meanstd{16.03}{0.25} & \meanstd{0.55}{0.01} & \meanstd{0.89}{0.01} \\
 & \cellcolor{blue!8}\textbf{PUFO} & \cellcolor{blue!8}\meanstd{\textbf{100.00}}{0.00} & \cellcolor{blue!8}\meanstd{\textbf{4.39}}{0.05} & \cellcolor{blue!8}\meanstd{\textbf{1.13}}{0.03} & \cellcolor{blue!8}\meanstd{\textbf{16.85}}{0.15} & \cellcolor{blue!8}\meanstd{0.57}{0.01} & \cellcolor{blue!8}\meanstd{0.91}{0.01} \\
\midrule
 & IBVS & \meanstd{97.60}{1.26} & \meanstd{5.48}{0.12} & \meanstd{1.30}{0.03} & \meanstd{9.25}{0.37} & \meanstd{\textbf{0.33}}{0.00} & \meanstd{0.74}{0.02} \\
 & PPO & \meanstd{75.20}{11.20} & \meanstd{5.11}{0.18} & \meanstd{1.21}{0.04} & \meanstd{13.29}{1.15} & \meanstd{0.58}{0.02} & \meanstd{0.75}{0.03} \\
\multirow{2}{*}{{\fontfamily{cmr}\selectfont Cruising}} & TACO & \meanstd{84.80}{13.44} & \meanstd{5.24}{0.33} & \meanstd{1.22}{0.02} & \meanstd{12.29}{1.20} & \meanstd{0.51}{0.03} & \meanstd{0.80}{0.03} \\
 & FPO++ & \meanstd{15.80}{20.79} & \meanstd{6.51}{0.99} & \meanstd{1.27}{0.08} & \meanstd{8.44}{3.10} & \meanstd{0.46}{0.08} & \meanstd{0.65}{0.08} \\
 & PolicyFlow & \meanstd{98.60}{1.65} & \meanstd{4.87}{0.06} & \meanstd{1.18}{0.02} & \meanstd{14.73}{0.52} & \meanstd{0.52}{0.01} & \meanstd{0.85}{0.01} \\
 & \cellcolor{blue!8}\textbf{PUFO} & \cellcolor{blue!8}\meanstd{\textbf{100.00}}{0.00} & \cellcolor{blue!8}\meanstd{\textbf{4.69}}{0.05} & \cellcolor{blue!8}\meanstd{\textbf{1.15}}{0.02} & \cellcolor{blue!8}\meanstd{\textbf{16.17}}{0.30} & \cellcolor{blue!8}\meanstd{0.55}{0.01} & \cellcolor{blue!8}\meanstd{\textbf{0.87}}{0.01} \\
\bottomrule
\end{tabular}
}
\endgroup
\end{table}

\begin{figure*}[!t]
\centering
\includegraphics[width=\textwidth]{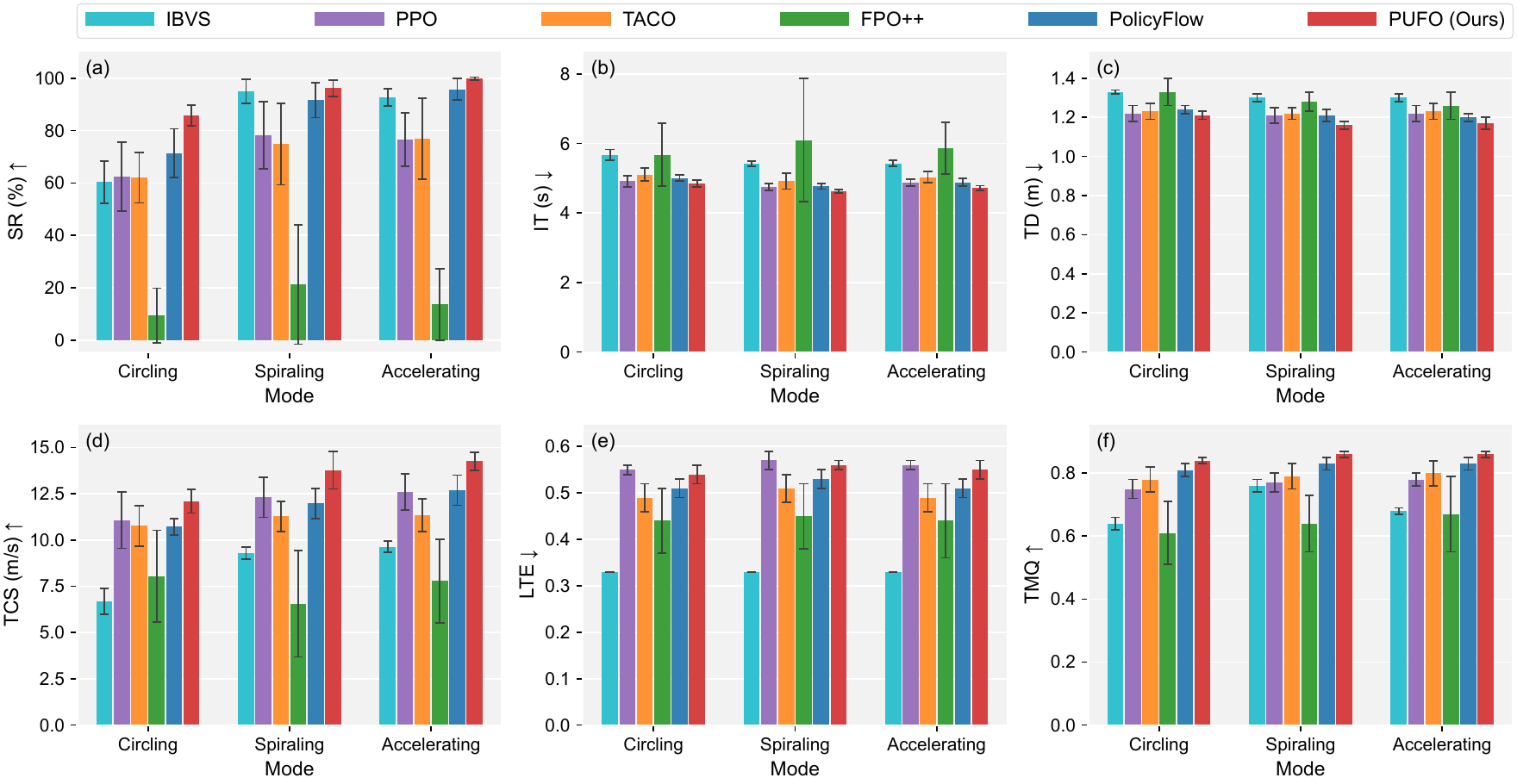}
\caption{Performance comparison of the six methods under
out-of-distribution target motions. Panels (a)--(f) show success
rate (SR), interception time (IT), terminal distance (TD),
terminal closing speed (TCS), line-of-sight tracking error (LTE),
and terminal maneuver quality (TMQ), respectively.
Bars represent mean values, and error bars indicate
standard deviations.}
\label{fig:ood_mode_performance}
\end{figure*}

Table~\ref{tab:testing_results_id} reports the testing results
under the ID modes. PUFO achieves $100\%$ SR across all three
modes, while also obtaining the shortest IT ($4.39$--$4.71\,\mathrm{s}$),
smallest TD ($1.13$--$1.15\,\mathrm{m}$), and highest TCS
($15.56$--$16.85\,\mathrm{m/s}$). Among the learning-based
baselines, PolicyFlow achieves relatively strong performance,
whereas PPO and TACO suffer noticeable SR drops in
{\fontfamily{cmr}\selectfont Cruising} ($75.20\%$ and $84.80\%$)
with high variance. FPO++ remains unreliable across all modes,
consistent with its unstable training convergence. In contrast,
the IBVS controller maintains the lowest LTE ($0.32$--$0.33$) by
keeping the target close to the image center, which reflects the
objective of image-based visual servoing. However, focusing on
image-plane centering makes the controller more conservative
during approach, resulting in longer interception times and
lower terminal closing speeds.

\subsubsection{Generalization Analysis}

To evaluate generalization to unseen target motions, we test the
six methods on the three OOD target motion modes over $500$
episodes per mode, following the same evaluation protocol and
zero-sampling scheme as in the ID tests.

Fig.~\ref{fig:ood_mode_performance} compares the six methods across
all evaluation metrics under the OOD modes. PUFO achieves the
highest SR in all three modes, together with the shortest IT,
smallest TD, and highest TCS and TMQ, while IBVS again maintains
the lowest LTE. In terms of performance degradation from ID to OOD motions, the
average SR of PUFO across the three modes decreases by only
$6.07\%$, whereas PolicyFlow, PPO, and TACO drop by $13.27\%$,
$19.07\%$, and $20.67\%$, respectively. PUFO thus maintains both the
highest OOD SR and the smallest degradation across unseen target
motions, demonstrating strong generalization capability.
 
\begin{figure}[!t]
\centering
\includegraphics[width=\linewidth]{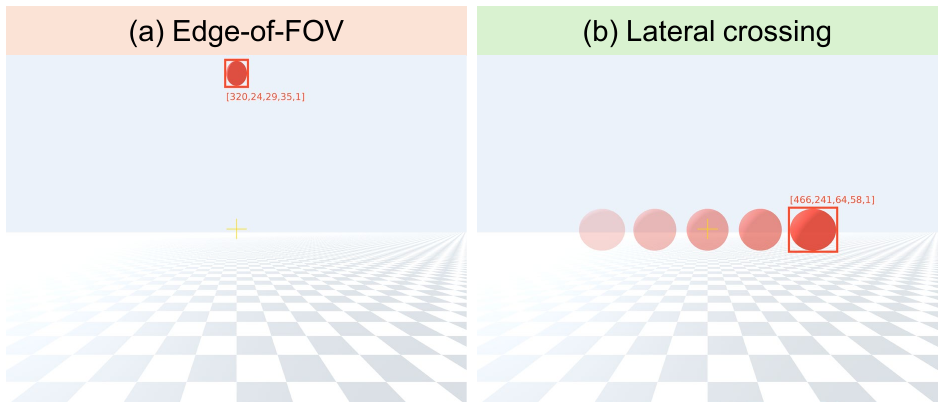}
\caption{Image-plane visualization of the two representative ambiguous
interception scenarios used for action distribution analysis. (a) Edge-of-FOV,
where the target is close to the image boundary. (b) Lateral crossing, where
similar observations may lead to different heading and timing choices.}
\label{fig:image_plane_ambiguous_scenarios} 
\end{figure}

\begin{figure}[!t]
\centering
\includegraphics[width=\linewidth]{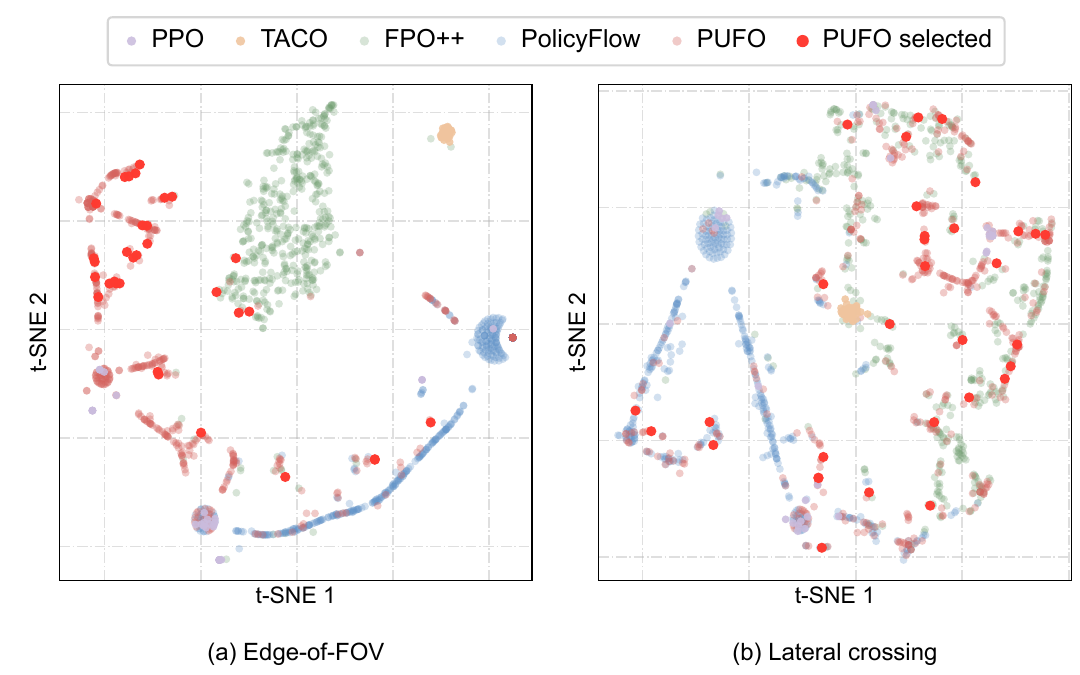}
\caption{t-SNE visualization of action samples from the five
methods within ambiguous state clusters. Scatter points
denote action samples, while PUFO selected
denotes the samples prioritized by regularized utility.}
\label{fig:multimodal_action_tsne}
\end{figure}

\subsubsection{Action Distribution Analysis}

We further analyze the action distributions of the learned
policies. To better evaluate the action behavior of different
methods, we query all learning-based methods on shared state
clusters selected from two representative ambiguous
interception scenarios, as illustrated in
Fig.~\ref{fig:image_plane_ambiguous_scenarios}, to generate
action samples:
\begin{itemize}
\item \textbf{Edge-of-FOV}: the target lies close to the
image boundary, requiring the policy to recover visual
alignment while maintaining approach motion.

\item \textbf{Lateral crossing}: the target moves laterally
relative to the interceptor, where similar observations
may correspond to different heading and timing choices.
\end{itemize}

Fig.~\ref{fig:multimodal_action_tsne} visualizes the resulting
action samples, where PUFO selected marks the action with the
highest regularized utility $g_t^{(i)}$ among the sampled
actions at each queried state. In both scenarios, the
Gaussian-policy baselines (PPO and TACO) collapse into compact,
unimodal clusters, reflecting their limited expressiveness under
ambiguous visual states. In contrast, the flow-based policies
(FPO++, PolicyFlow, and PUFO) span much broader, non-Gaussian
regions of the action space under the same state clusters.
Notably, PUFO covers multiple distinct action branches, and its
selected samples remain distributed across different regions
rather than collapsing into a single cluster. This indicates
that utility-guided weighting preserves multimodal action
diversity while steering policy updates toward diverse
high-utility maneuvers.

\subsection{Ablation Studies} 

To verify the effectiveness of the key components in PUFO,
we conduct ablation studies under different training variants.
These comparisons evaluate the contribution of the proposed
design choices and the performance sensitivity of
utility-guided matching across guidance settings.

\subsubsection{Guided Matching Module}

\begin{figure*}[!t]
\centering
\includegraphics[width=0.95\textwidth]{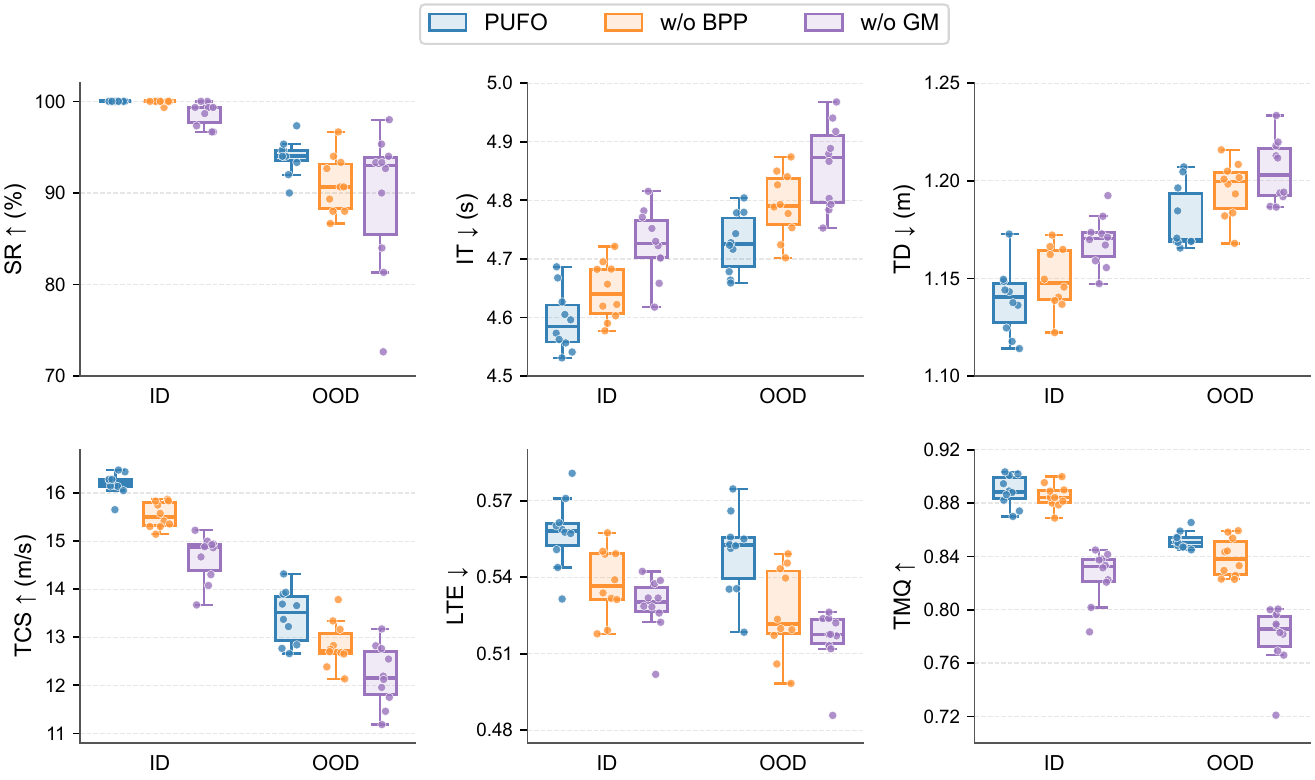}
\caption{Ablation study of utility-guided matching under
in-distribution and out-of-distribution target motions. PUFO
is compared with variants without the behavioral proximity
penalty (w/o BPP) and without guided matching (w/o GM).
Box plots show the distributions of six evaluation metrics,
with arrows indicating the preferred direction of each metric.}
\label{fig:ablation_performance}
\end{figure*}

We first evaluate the components directly associated with
utility-guided matching by comparing PUFO against two ablated
variants:
\begin{itemize}
\item \textbf{w/o BPP}: sets $\lambda_{\mathrm{prox}}=0$,
retaining the utility-guided matching objective while removing
the behavioral proximity penalty in
\eqref{eq:regularized_utility_score}.

\item \textbf{w/o GM}: removes the utility-guided matching
objective from policy optimization.
\end{itemize}
All variants are trained under the same training configuration
and evaluated over $500$ episodes per target motion mode using
zero-sampling, with results aggregated separately for the ID and
OOD groups.

Fig.~\ref{fig:ablation_performance} compares the ablation
results under both ID and OOD conditions, where the complete
PUFO achieves the best overall performance. Removing the
proximity penalty increases IT and reduces TCS and TMQ, with a
more pronounced drop in OOD SR, supporting the role of the
proximity penalty in stabilizing the guidance derived from
regularized utility. Removing guided matching leads to larger
degradations in interception efficiency and TMQ, together with
a wider spread of OOD SR. These results demonstrate the benefit
of using action-specific utility estimates to guide policy
optimization.

\subsubsection{Observation Design}

\begin{figure}[t]
\centering
\includegraphics[width=\linewidth]{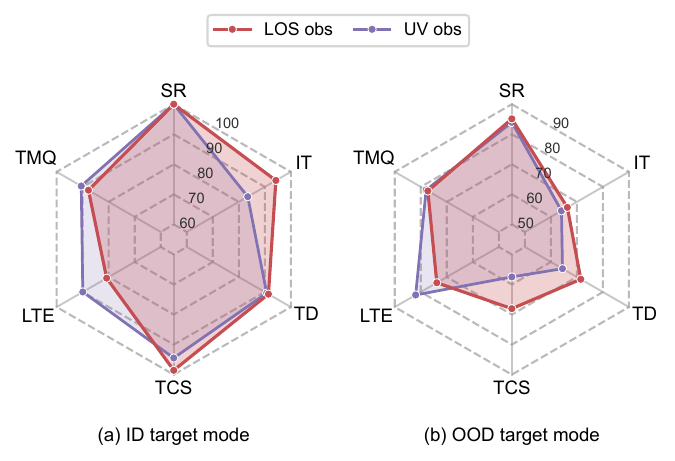}
\caption{Ablation study on observation design. We compare
PUFO with line-of-sight vector observations against the variant
with image-plane $(u,v)$ observations under in-distribution and
out-of-distribution target modes. The radar plots show the
normalized performance across evaluation metrics, where larger
values indicate better performance.}
\label{fig:ablation_uv_obs}
\end{figure}

We evaluate the observation design by comparing PUFO
with LOS-vector observations and the variant using image-plane
$(u,v)$ observations. The $(u,v)$ observation encodes the
target position on the image plane and mainly reflects
two-dimensional visual alignment, whereas the LOS-vector
observation preserves the target bearing in the body frame
and provides a three-dimensional directional cue for
interception. For each target motion mode, each observation
design is tested over $250$ episodes under the same task settings.
Both variants use zero-sampling during evaluation.

Fig.~\ref{fig:ablation_uv_obs} shows that the LOS-vector
observation improves the normalized performance on most metrics
in both ID and OOD tests. The $(u,v)$ variant remains
competitive on LTE due to its direct image-plane encoding,
but provides weaker guidance for terminal approach and
maneuver quality. This comparison indicates that maintaining
image-plane alignment alone does not ensure effective
interception. Expressing the target bearing in the body frame
provides an explicit directional cue for approaching the
target. The improvements across both ID and OOD motions
support the effectiveness of the LOS-vector observation design.
 
\subsubsection{Sensitivity to the Number of Sampled Actions}

\begin{figure}[!t]
\centering
\includegraphics[width=0.88\linewidth]{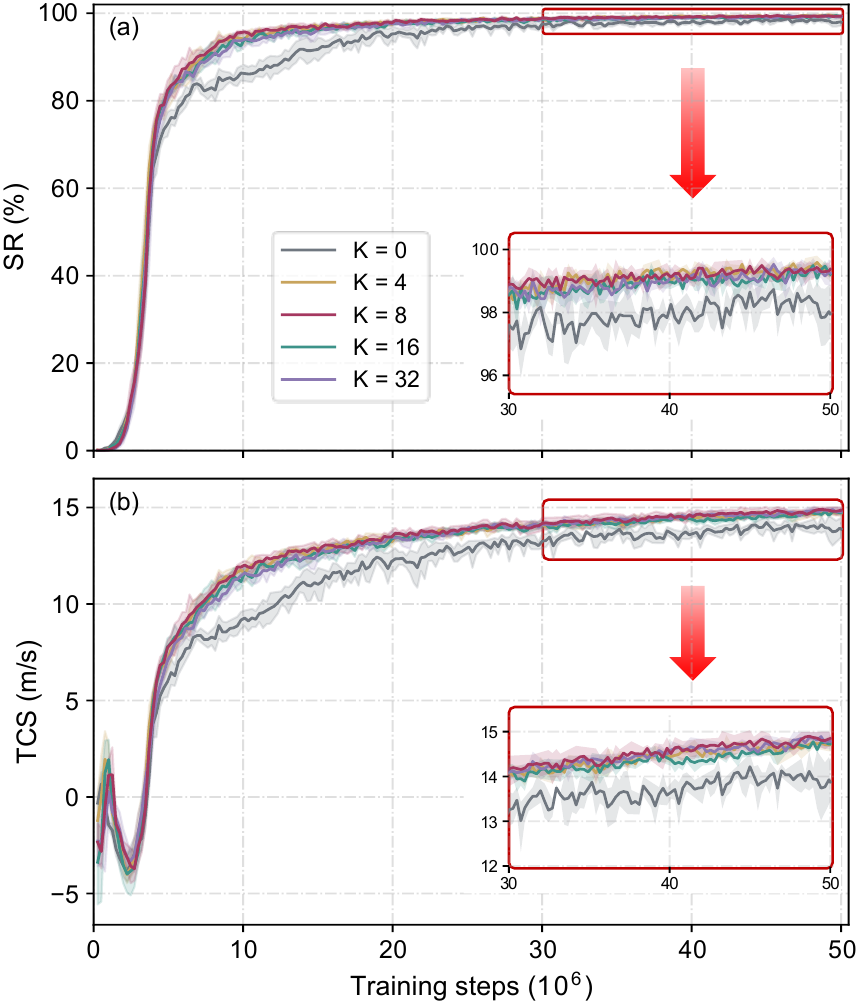}
\caption{Training performance of PUFO with different
numbers $K$ of sampled actions. The upper and lower
panels show success rate (SR) and terminal closing speed
(TCS), respectively. $K=0$ denotes the variant without
guided matching. Curves are averaged over five random
seeds, and shaded regions indicate variation across runs.
Insets provide enlarged views of the highlighted
training intervals.}
\label{fig:action_prior_number_sensitivity}
\end{figure}

\begin{figure}[!t]
\centering
\includegraphics[width=\linewidth]{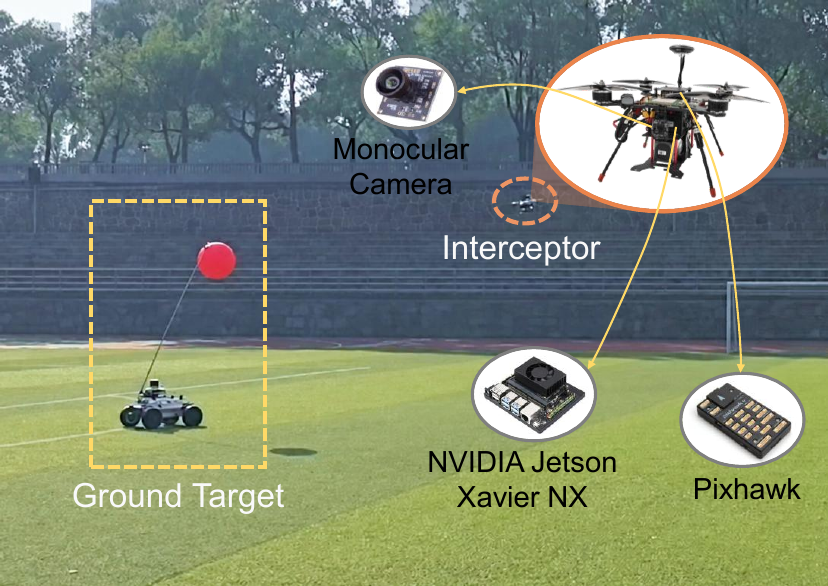}
\caption{Experimental setup for outdoor interception of a ground
target. A red balloon attached to a remotely controlled ground
vehicle serves as the moving target, and the interception
quadrotor is equipped with a monocular camera, an NVIDIA Jetson
Xavier NX, and a Pixhawk flight controller.}
\label{fig:ground_experimental_setup}
\end{figure}

\begin{table*}[!b]
\makeatletter\def\@captype{figure}\makeatother
\centering
\includegraphics[width=\textwidth]{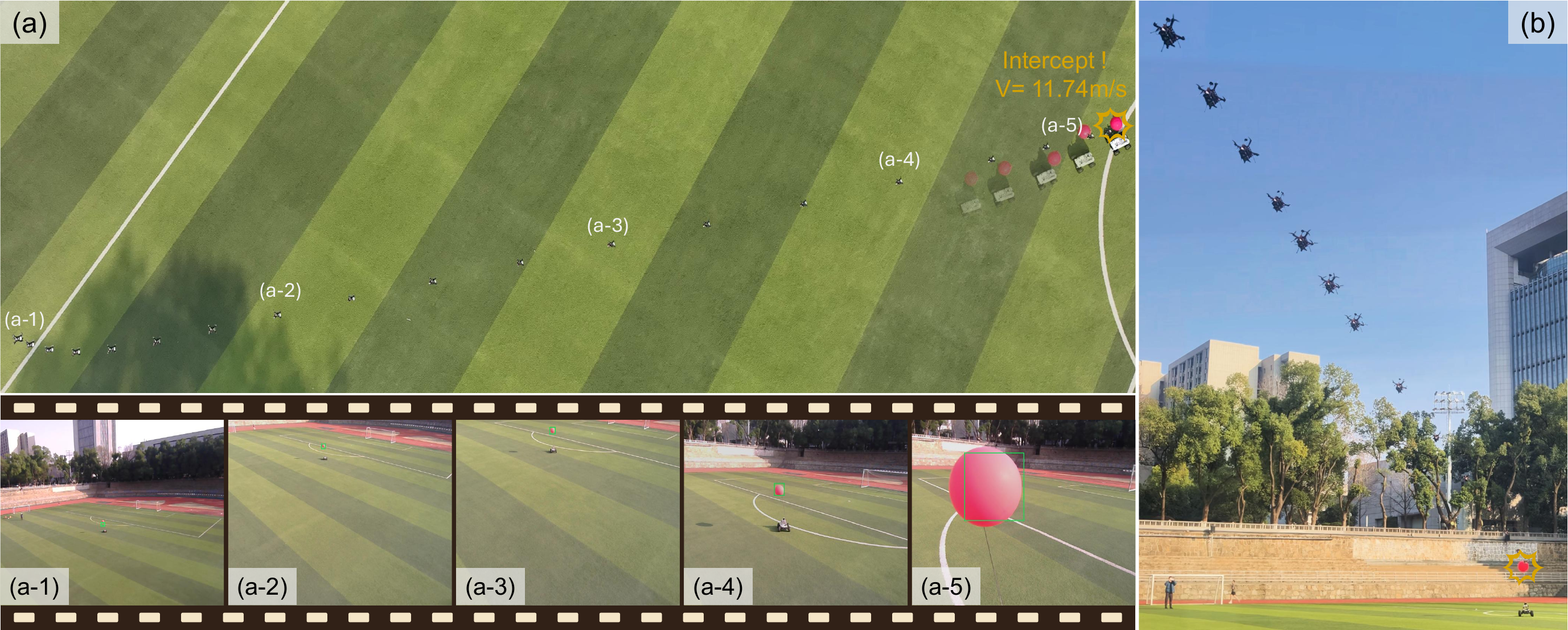}
\caption{Outdoor interception of a moving ground target.
The quadrotor intercepts the target at $11.74\,\mathrm{m/s}$.
(a) Overhead composite view of the interception maneuver, with
corresponding onboard camera images and target detections at
the stages marked (a-1)--(a-5). (b) Side-view composite showing
the quadrotor's descent toward the target.}
\label{fig:outdoor_ground_interception}
\end{table*}

We further examine the effect of the number of sampled
actions $K$ in utility-guided matching.
All variants are trained under the same ID target motion
settings and training configuration, differing only in $K$.
The $K=0$ variant disables guided matching and serves
as the baseline.

Fig.~\ref{fig:action_prior_number_sensitivity} shows that
guided matching improves both SR and TCS compared with the
$K=0$ baseline, supporting the benefit of using action-specific
utility estimates to guide policy optimization.
For $K\in\{4,8,16,32\}$, the learning curves exhibit similar
trends and achieve comparable SR and TCS, indicating robustness
to the choice of $K$ within the tested range.
Increasing $K$ does not yield consistent performance gains.
We adopt $K=8$ in this work, which achieves competitive
performance on both metrics with a moderate number
of sampled actions.

\section{Outdoor Flight Experiments}
\label{sec:outdoor_experiments}

In this section, we evaluate the practicality of PUFO
through outdoor flight experiments involving ground and aerial
targets, demonstrating high-speed visual interception using
onboard sensing under real flight conditions.

\subsection{Deployment Platform and Setup}

The same interception quadrotor is used for both ground and
aerial target experiments.
The quadrotor is powered by a 6S 10,000\,mAh LiPo battery and uses four three-bladed, 7-inch propellers. Its onboard sensing system includes a GPS receiver and a monocular camera with a resolution of $640\times480$ pixels and a horizontal FOV of $90^\circ$. An NVIDIA Jetson Xavier NX runs the YOLOv11n detector and the interception policy. A Pixhawk flight controller running PX4 firmware executes the CTBR commands generated by the policy. The trained policy is exported to ONNX format for onboard inference.

For safety and cost considerations, red balloons serve as
surrogate interception targets in both experiments.
In the ground experiments, the balloon is attached to a remotely
controlled vehicle, as shown in
Fig.~\ref{fig:ground_experimental_setup}.
The aerial experiments use a balloon suspended beneath a
manually piloted carrier drone, as shown in
Fig.~\ref{fig:s2r_transfer}.
The two settings present different motion characteristics.
The ground target moves at a nearly constant height, whereas
the aerial target allows altitude variations and is subject
to wind disturbances, introducing additional variability
in target motion and increasing the demands on visual
interception.
 
\subsection{Ground Target Interception}

\begin{figure}[!t]
\centering
\includegraphics[width=\linewidth]{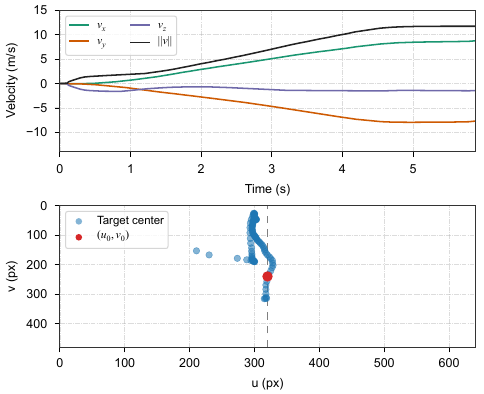}
\caption{Flight measurements during ground target interception.
The upper panel shows the interceptor's velocity components and
speed. The lower panel shows the image-plane distribution of
detected target centers, with the image center $(u_0,v_0)$ marked
in red and the vertical reference line $u=u_0$ shown as a gray
dashed line.}
\label{fig:outdoor_ground_performance}
\end{figure}

\begin{table*}[!b]
\makeatletter\def\@captype{figure}\makeatother
\centering
\includegraphics[width=\textwidth]{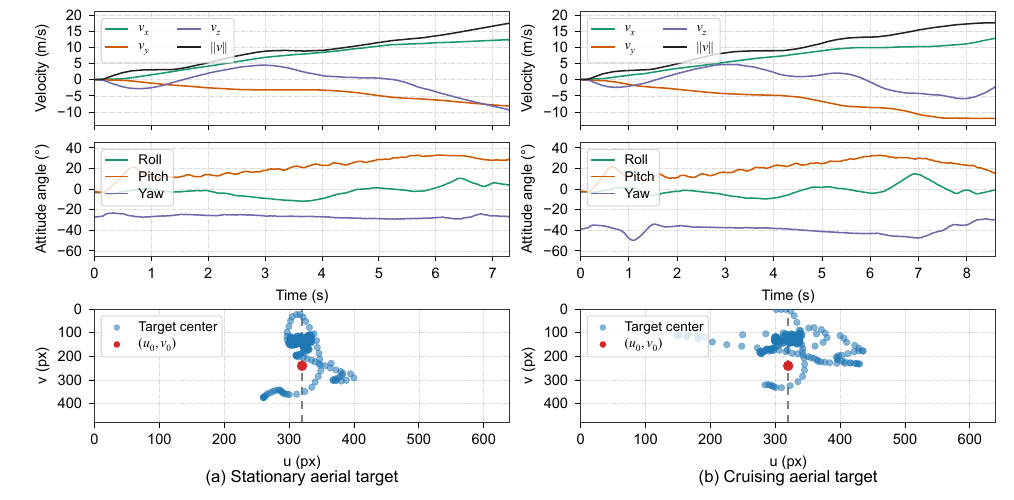}
\caption{Flight measurements of PUFO during interception of
(a) a stationary aerial target and (b) a cruising aerial target.
The top and middle rows show the interceptor's velocity and attitude
profiles, respectively. The bottom row shows the image-plane
distributions of detected target centers, with the image center
$(u_0,v_0)$ marked in red and the vertical reference line $u=u_0$
shown as a gray dashed line.}
\label{fig:outdoor_experiment_performance}
\end{table*}

We first evaluate PUFO through interception experiments
with a ground target. The maximum flight speed of the
interception quadrotor is limited to $12\,\mathrm{m/s}$
to ensure experimental safety.
The remotely controlled ground vehicle moves the target at
approximately $1.5\,\mathrm{m/s}$.
 
Fig.~\ref{fig:outdoor_ground_interception} presents the
interception maneuver and corresponding onboard camera images.
The overhead and side views show the quadrotor closing on the
moving target while descending toward its height. Target
detections are visible in the onboard images at the five marked
stages, including the terminal approach. The quadrotor completes
interception at $11.74\,\mathrm{m/s}$, approaching the imposed
speed limit.
The flight measurements in
Fig.~\ref{fig:outdoor_ground_performance} further characterize
the maneuver. The interceptor accelerates during most of the
approach before reaching a nearly constant speed close to
$12\,\mathrm{m/s}$. The detected target centers are concentrated
near the vertical reference line $u=u_0$, while their vertical
positions span a wider range in the image plane. This pattern
indicates that the target remains approximately aligned with
the image center horizontally while its vertical position
changes during the descending approach. Together, these results
demonstrate that PUFO coordinates acceleration and descent
to intercept a moving ground target using onboard visual
feedback.

\subsection{Aerial Target Interception}

\begin{figure*}[!t]
\centering
\includegraphics[width=\textwidth]{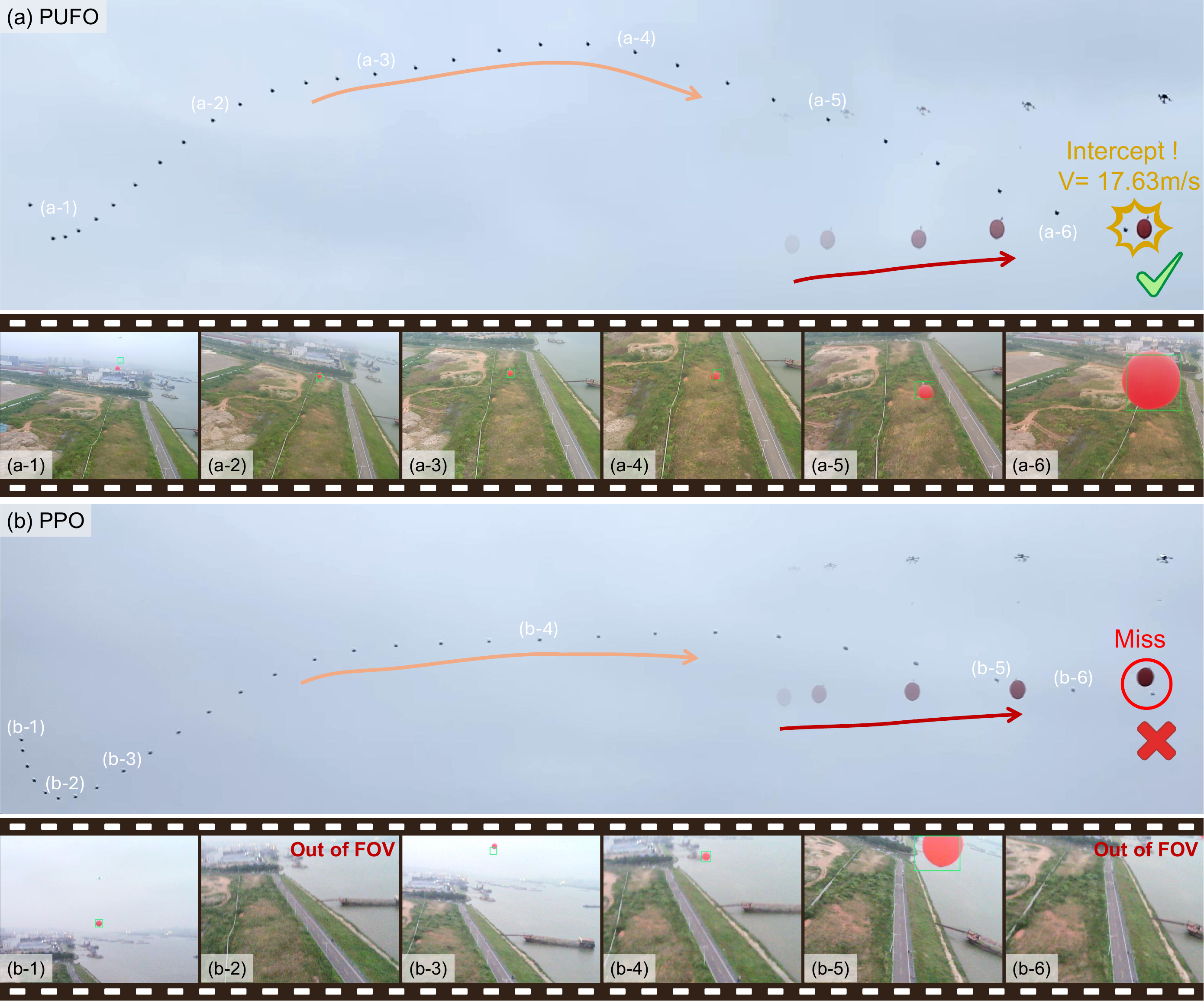}
\caption{Comparison of PUFO and PPO in outdoor interception
of a cruising aerial target. Panels (a) and (b) show composite
trajectories with corresponding onboard camera views in
(a-1)--(a-6) and (b-1)--(b-6), where the orange and red arrows
indicate the motion trends of the interceptor and the target,
respectively. PUFO preserves target visibility throughout the
approach and achieves interception at $17.63\,\mathrm{m/s}$.
In contrast, PPO loses sight of the target at (b-2) and again
during the terminal approach at (b-6), ultimately missing the
target.}
\label{fig:outdoor_experiment_cruising}
\end{figure*}

We further conduct aerial target interception experiments to
evaluate PUFO under variable target motion and outdoor wind
disturbances (Beaufort scale 3--4, $3.4$--$7.9\,\mathrm{m/s}$).
For a stationary aerial target, Fig.~\ref{fig:s2r_transfer}
shows the quadrotor intercepting it at $17.47\,\mathrm{m/s}$.
The corresponding flight measurements in
Fig.~\ref{fig:outdoor_experiment_performance}(a) show steady
acceleration over approximately $7.3\,\mathrm{s}$, with the
pitch angle increasing during acceleration and easing slightly
near interception while the yaw angle remains nearly constant.
In the image plane, the detected target centers remain clustered
near the vertical reference line $u=u_0$ horizontally while
shifting vertically during the approach.

We then evaluate interception of a cruising aerial target,
with the carrier drone manually piloted away from the
interceptor at approximately $4\,\mathrm{m/s}$.
Fig.~\ref{fig:outdoor_experiment_cruising} compares the
interception maneuvers of PUFO and PPO. PUFO maintains
target visibility while accelerating toward the receding
target and completes interception at $17.63\,\mathrm{m/s}$.
The onboard views in (a-1)--(a-6) show the target remaining
within the camera FOV throughout the illustrated
stages. In contrast, PPO loses sight of the target at (b-2).
Although the target subsequently reappears, it approaches
the image boundary at (b-5) and leaves the FOV
again at (b-6), during the terminal approach. This loss
interrupts the visual feedback needed for terminal alignment,
and the quadrotor ultimately misses the target. The comparison
highlights the importance of preserving target visibility
while closing the distance at high speed.

Fig.~\ref{fig:outdoor_experiment_performance}(b) presents the
corresponding flight measurements of PUFO for the cruising
aerial target. Compared with the stationary case, intercepting
the receding target requires a longer pursuit of approximately
$8.6\,\mathrm{s}$ and more pronounced roll and yaw adjustments
to align the flight direction with the moving target, while the
pitch angle still rises during acceleration and decreases near
interception. Consistently, the detected target centers span a
wider horizontal range in the image plane rather than remaining
tightly centered, yet stay well within the camera FOV.
These measurements confirm that PUFO coordinates high-speed
acceleration, attitude control, and target visibility under
outdoor wind and target motion.

\section{CONCLUSIONS} 
\label{sec:conclusions}

This article presented PUFO, a flow-based online RL framework for
autonomous high-speed visual interception using onboard sensing.
PUFO combines a conditional CNF policy representation with a
velocity-field proximal surrogate, and introduces utility-guided
matching to evaluate actions sampled from a reference policy
using an action-conditioned utility critic and a behavioral
proximity penalty. By constructing regularized utility-weighted
matching targets, PUFO turns the expressiveness of flow policies
into an active policy-improvement signal during training without
introducing selection overhead at deployment. In simulation, PUFO
achieved $100\%$ SR across all ID target motion modes and limited
the average ID-to-OOD SR degradation to $6.07\%$, less than half
that of the closest baseline, while ablation studies confirmed
the contributions of utility-guided matching, the behavioral
proximity penalty, and body-frame LOS observations. Zero-shot
outdoor flight experiments on a physical quadrotor against moving
ground and aerial targets under wind disturbances further
validated the practicality and S2R transferability of the
proposed framework.

A few limitations remain in the current framework. First, our
perception pipeline relies on a frame-based 2D detector. In
open-world scenes with cluttered backgrounds, severe motion blur, or
prolonged occlusions, detection dropouts can still disrupt
closed-loop visual feedback. Second, this study focuses on
open-air, obstacle-free interception scenarios with a single
non-adversarial target, without explicitly accounting for dense
obstacles or evasive target behaviors.

Future work will explore occlusion-aware visuomotor
representations and active target re-acquisition to improve
open-world interception robustness. In addition, extending
flow-based RL to multi-robot coordination against agile
evasive targets in cluttered environments represents a
promising direction for further investigation.

\bibliographystyle{IEEEtran}
\bibliography{reference}

\null\newpage
\begin{IEEEbiography}[{\includegraphics[width=1in,height=1.25in,clip,keepaspectratio]{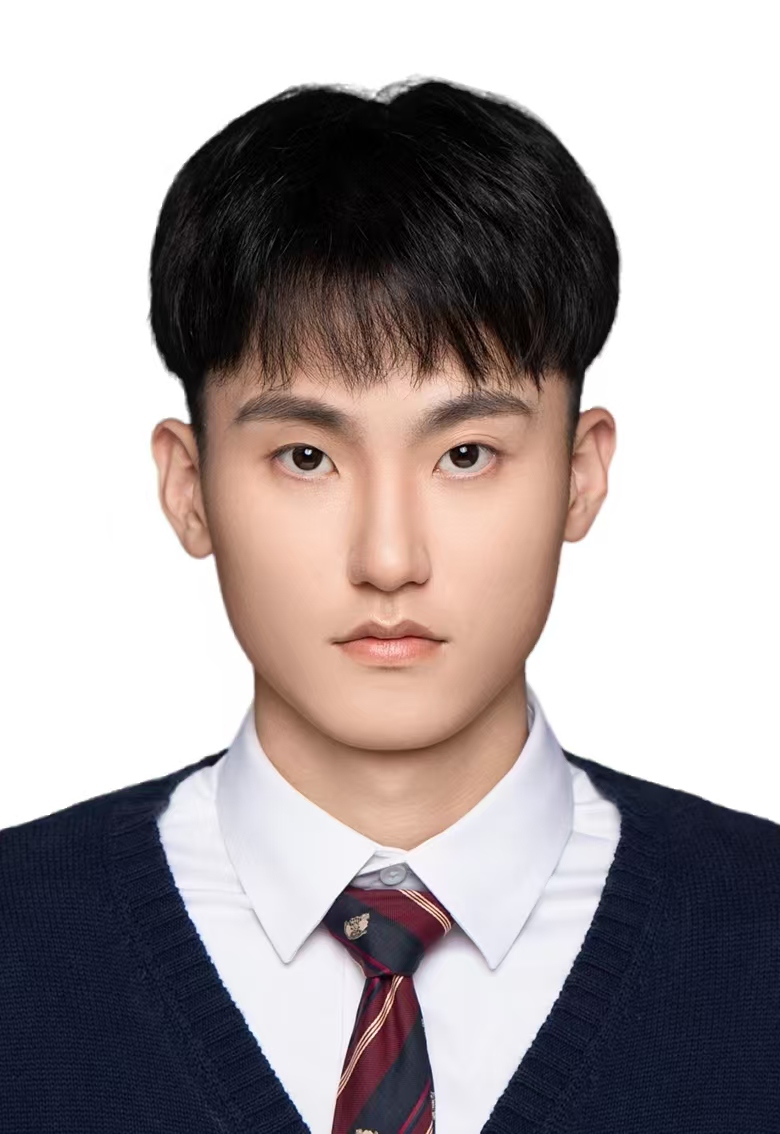}}]{Zhongkai Chen}
received the B.E. degree from the School of Aerospace Engineering,
Huazhong University of Science and Technology, Wuhan, China, in 2023.
He is pursuing the Ph.D. degree in control science and
engineering with the College of Intelligence Science and Technology,
National University of Defense Technology, Changsha, China.
His research interests include deep reinforcement learning,
large language models, and quadrotor control.
\end{IEEEbiography}
\vspace{-2.68em}

\begin{IEEEbiography}[{\includegraphics[width=1in,height=1.25in,clip,keepaspectratio]{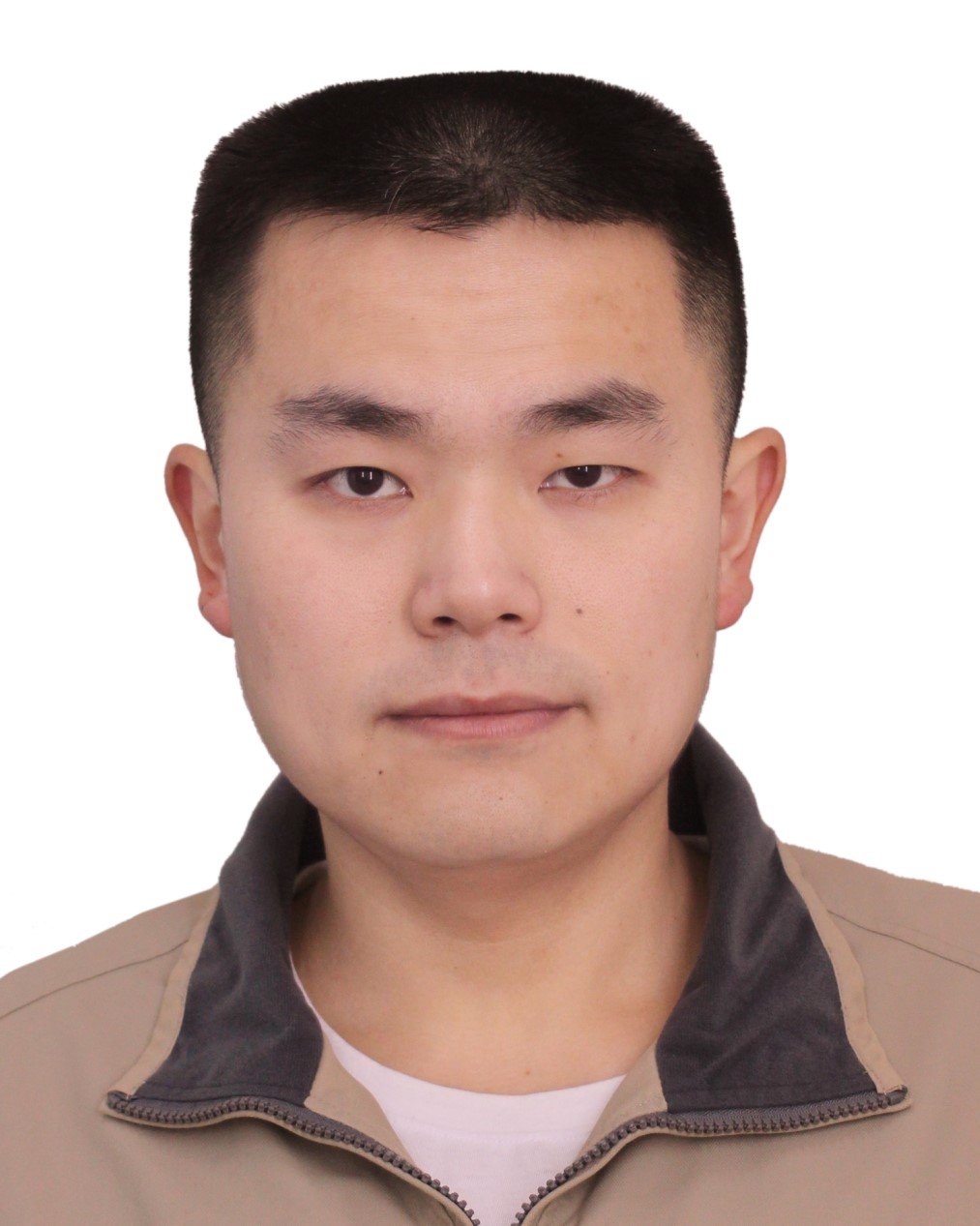}}]{Xiaojia Xiang}
received the B.E., M.S., and Ph.D. degrees in automatic control from
the National University of Defense Technology (NUDT), Changsha, China,
in 2003, 2007, and 2016, respectively.

He is currently a Professor with the College of Intelligence Science
and Technology, NUDT. He is currently in the field of mission planning,
autonomous and cooperative control of unmanned systems.
\end{IEEEbiography}
\vspace{-2.68em}

\begin{IEEEbiography}[{\includegraphics[width=1in,height=1.25in,clip,keepaspectratio]{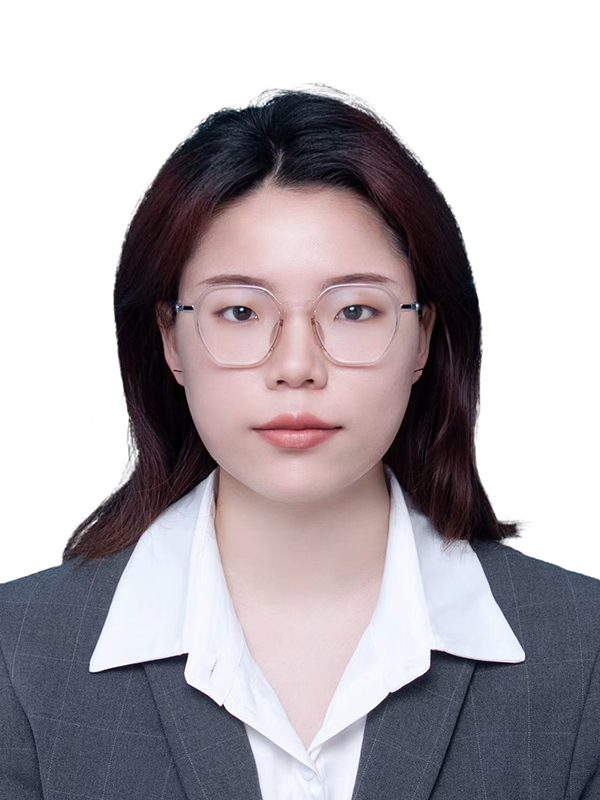}}]{Jiali Liu}
received the B.E. degree in college of mechatronic engineering from
North University of China, Taiyuan, China, in 2021, and the M.S. degree
in unmanned system research institute from the Northwestern
Polytechnical University, Xi'an, China, in 2024.

She is currently pursuing her Ph.D. degree in the College of
Intelligence Science and Technology at National University of Defense
Technology (NUDT). She is currently in the field of autonomous and
cooperative control of unmanned systems.
\end{IEEEbiography}
\vspace{-2.68em}

\begin{IEEEbiography}[{\includegraphics[width=1in,height=1.25in,clip,keepaspectratio]{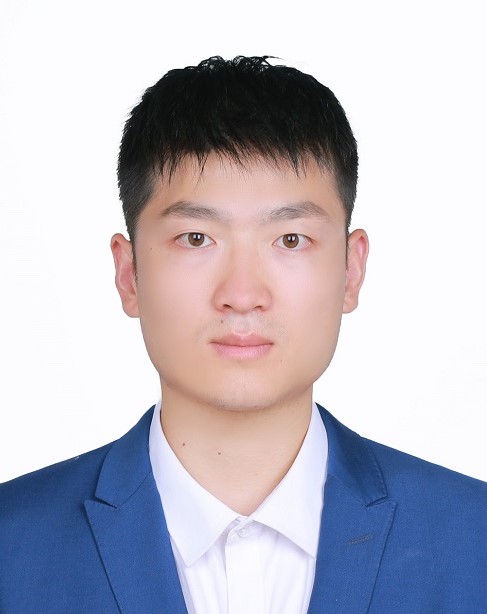}}]{Chao Yan}
(Member, IEEE) received the B.E. degree in electrical engineering and
automation from China University of Mining and Technology, Xuzhou,
China, in 2017, and the M.S. and Ph.D. degrees in control science and
engineering from the National University of Defense Technology,
Changsha, China, in 2019 and 2023, respectively.

He is currently an Associate Professor with the College of Automation
Engineering, Nanjing University of Aeronautics and Astronautics,
Nanjing, China. He was a visiting Ph.D. student with the School of
Mechanical and Aerospace Engineering, Nanyang Technological University,
Singapore, from 2021 to 2022. His research interests include deep
reinforcement learning and cooperative control of AAV swarms.
\end{IEEEbiography}
\vspace{-2.68em}

\begin{IEEEbiography}[{\includegraphics[width=1in,height=1.25in,clip,keepaspectratio]{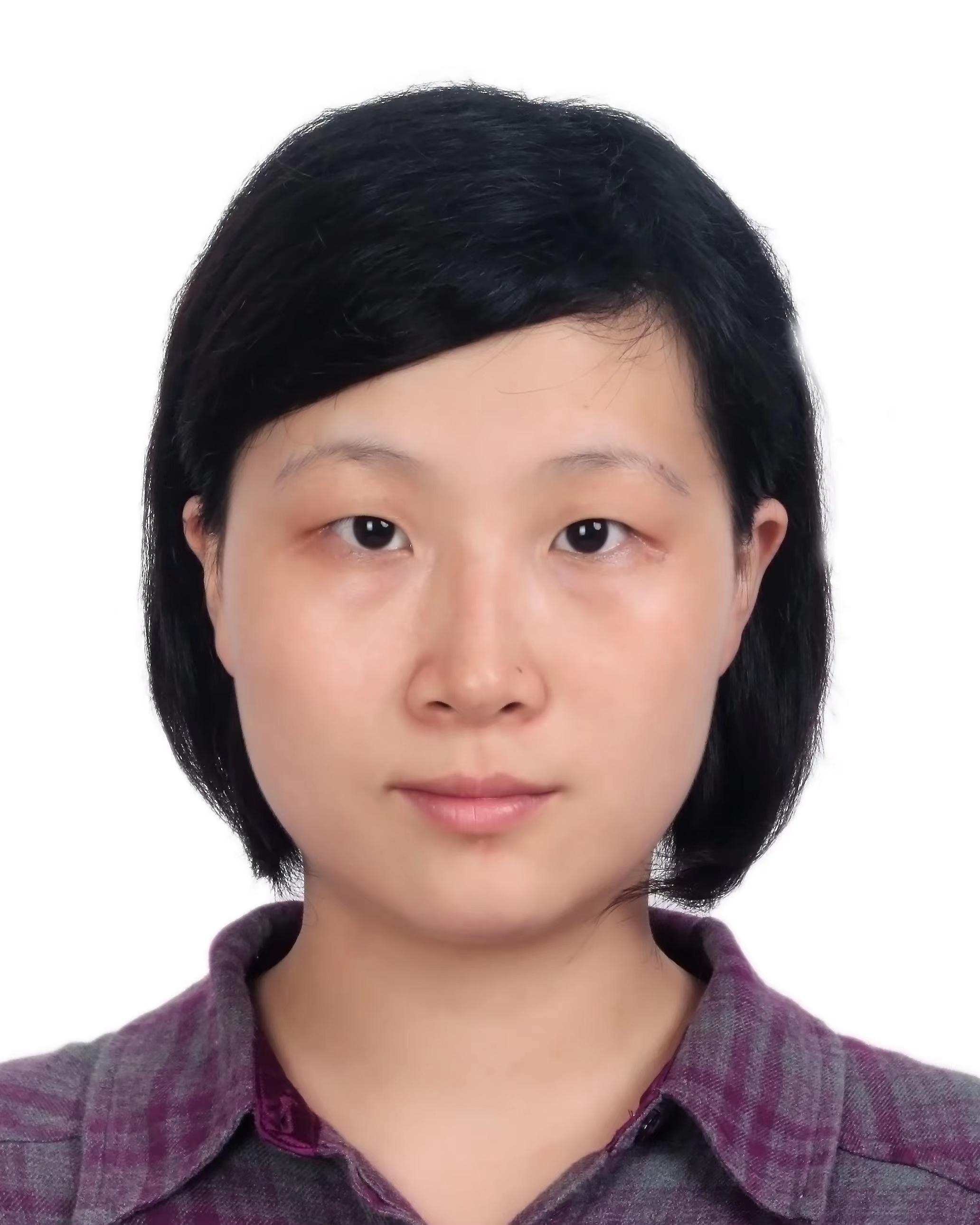}}]{Han Zhou}
received the B.E., M.S., Ph.D. degrees in control science and
engineering from the National University of Defense Technology (NUDT),
Changsha, China, in 2007, 2009, and 2015, respectively.

She is currently an Associate Professor with the College of
Intelligence Science and Technology, NUDT. Her current research
interests include cooperative control of unmanned systems and
biomimetic robotics.
\end{IEEEbiography}
\vspace{-2.68em}

\begin{IEEEbiography}[{\includegraphics[width=1in,height=1.25in,clip,keepaspectratio]{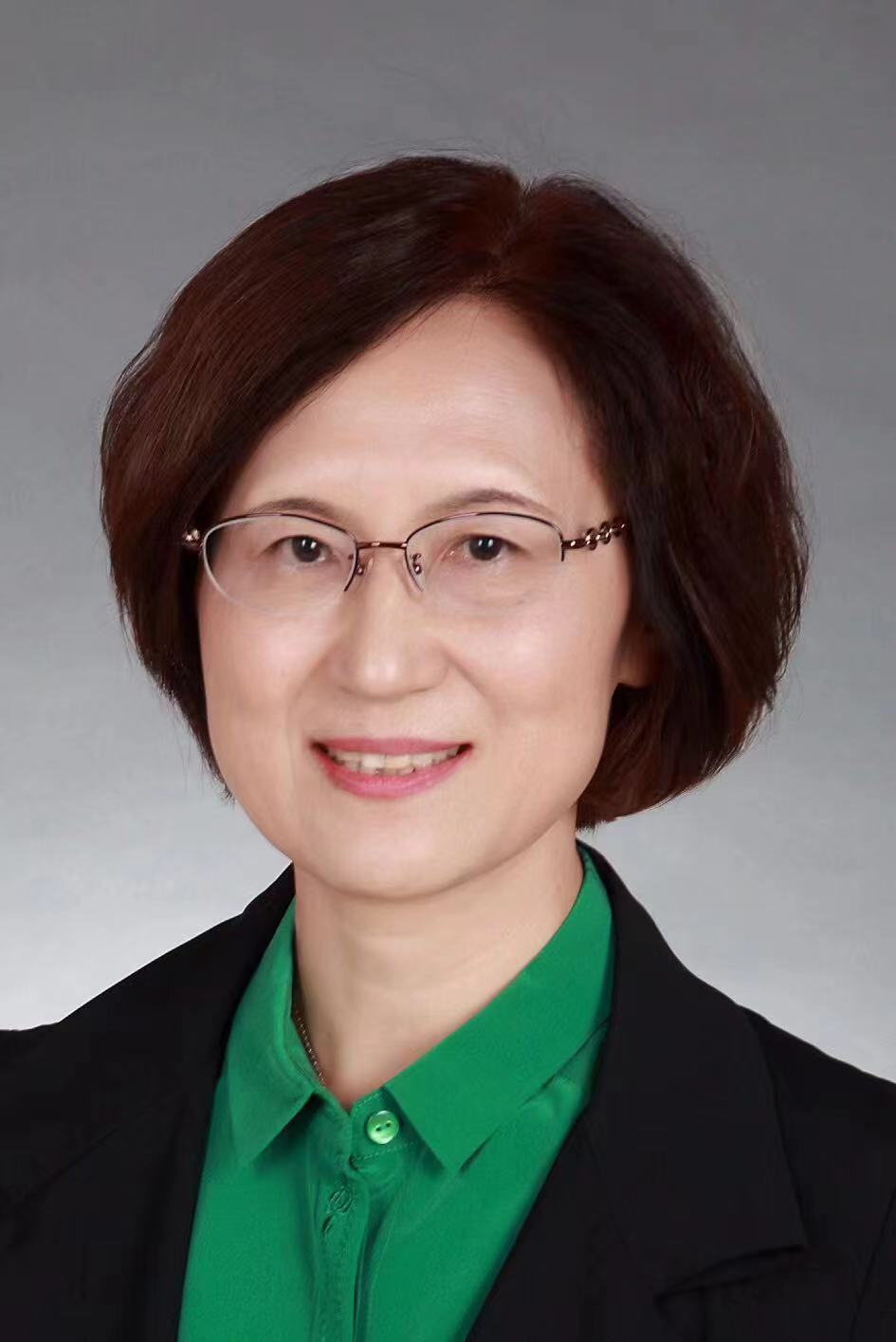}}]{Jie Jiang}
born in 1960 in Harbin, China. She received the graduation degree in automatic control from the Department of Automatic Control, National University of Defense Technology, Changsha, China, in 1983, and the master's degree in guidance, navigation, and control from the First Research Institute of the Ministry of Aerospace Industry, Beijing, China, in 1988. She is a Researcher and Chief Engineer at the China Academy of Launch Vehicle Technology, Beijing. In 2015, she was elected as an Academician of the Chinese Academy of Sciences.
\end{IEEEbiography}

\vfill

\end{document}